\documentclass[11pt,a4paper]{article}
\usepackage{times,latexsym}
\usepackage{url}
\usepackage[T1]{fontenc}
\usepackage{booktabs}
\usepackage{graphicx}

\usepackage[acceptedWithA]{tacl2021v1}

\usepackage{xspace,mfirstuc,tabulary}

\newif\iftaclinstructions
\taclinstructionsfalse %
\iftaclinstructions
\renewcommand{\confidential}{}
\renewcommand{\anonsubtext}{(No author info supplied here, for consistency with
TACL-submission anonymization requirements)}
\newcommand{\instr}
\fi

\iftaclpubformat %

\else

\fi

\usepackage{custom}

 \newcommand{\datarelease}{\url{https://www.idiap.ch/dataset}}    

\title{Linguistic Competence as Knowledge of Paradigms:\\ Pattern-Structured Evaluation of LLMs}

\author{
  Chunyang Jiang
  \\
  Idiap Research Institute, Martigny
  \\
  University of Geneva, Geneva
  \\
  Switzerland
  \\
  \texttt{chunyang.jiang@unige.ch}
  \And
  Paola Merlo
  \\
  Idiap Research Institute, Martigny
  \\
  University of Geneva, Geneva
  \\
  Switzerland
  \\
  \texttt{Paola.Merlo@unige.ch}
}

\date{}

\begin{document}
\pagebreak
\onecolumn

\pagebreak

\twocolumn

\maketitle
\begingroup\renewcommand{\thefootnote}{}\footnotetext{This is a pre-MIT Press publication version of the paper, accepted to Transactions of the Association for Computational Linguistics.}\endgroup

\begin{abstract}

Evaluation of linguistic competence in large language models often relies on binary acceptability judgments over minimal pairs, a single–bit piece of information that compresses behaviour and hides structure. 
We extend intrinsic evaluation with paradigm-based, pattern–structured tasks. 
Across 67 phenomena, pattern-based tasks separate models in 88\% of cases, where minimal–pair accuracy saturates. %
An analysis of the error profiles shows multi-facetted, phenomenon-specific mixtures of failures and distinguishes models by how they fail, not only by how often.
Also,  
few-shot learning produces uneven improvements across pattern categories and evaluation protocol.
Our findings indicate that assessing linguistic competence in large language  models cannot be summarised by a single judgment, even if referring to a single linguistic phenomenon, but is more richly described by a profile across pattern structure, error type, and task-solving protocols.

\end{abstract}

\section{Introduction}

Large language models (LLMs)  show such advanced text processing abilities, in tasks like  translation, summarisation, question answering, that it has been concluded that they have good formal knowledge of the syntactic and semantic properties of language \cite{mahowald-etal2024}. This level of competence is considered essential to assume that LLMs ``understand'' the language they process. And yet, when tested directly on datasets that encode knowledge of language, results are jagged and vary by linguistic construction \cite{warstadt-etal-2020-blimp-benchmark,sinha-etal-2023-language,someya-etal-2024-jcola,ide2024make,hu-etal-2026-string}.

To reach these mixed conclusions, evaluation of linguistic competence in large language models has largely relied on binary acceptability judgments over minimal pairs: does a model assign higher probability to the grammatical sentence than to its minimally differing ungrammatical counterpart~\citep{linzen-etal-2016-assessing,warstadt-etal-2020-blimp-benchmark}? This single–bit decision is well controlled, easy to compute and compare across systems, but it compresses model behaviour and hides input structure. 
There is reason to think that binary acceptability judgments, while a powerful evaluation baseline,  reduce variance.
Ceiling and floor effects are common: for some phenomena nearly all contemporary models succeed; for others most fail~\citep{sakaguchi2020winogrande, warstadt-etal-2020-blimp-benchmark,someya-etal-2024-jcola}. %
When models converge toward very high or very low accuracy, variance collapses and apparent equivalences mask important differences in how systems represent and use linguistic knowledge. 
Also, binary judgments give rise to diagnostic gaps, as minimal pairs can conflate distinct sources of difficulty.
For example, morphological agreement, long-distance dependency, and lexical selection may all be implicated in a single contrast. As a consequence, using binary judgments reveals that a violation is detected, but not on which constraint the model relied to take that decision.  
Finally, standard reports focus on a single score for each phenomenon, which makes it difficult to identify systematic error profiles that might distinguish architectural or training choices.

We think that more expressive evaluation datasets are needed to overcome the limitations of minimal pairs, and that a general assessment of linguistic competence in LLMs must include knowledge of the systematic nature of linguistic properties. Languages are rich in such systems, the paradigms of underlying grammatical rules.  Most commonly, the notion of paradigm describes the words that stem from the same lexeme, and introduces the morphological notion that words are not composites of simple concatenative parts, but are themselves parts of a systematic whole \citep{matthews1991,kastner2019templatic}. In syntax, a paradigm is the set of sentences that reveals an underlying property, for example verb alternations \citep{Levin93}. They are the set of forms one studies in learning a morphologically-inflected language or the contrastive set of sentences a syntactician investigates to infer underlying rules. Seen as paradigms, words or sentences are not distinct, separated elements, but are the dimensions of a more abstract differentiation. In a different, but not unrelated, connotation, the notion of paradigmatic relation  is also often opposed to the notion of syntagmatic relation (as introduced as far back as de Saussure), as the set of expressions that can be substituted in a context, and are therefore in a second-order statistical relation with the observed sentence or word \cite{rapp-2002-computation}. 

Paradigms capture the relational and systematic nature of linguistic elements, indicating that variation is meaningful.
Like in  a mathematical system of equations --- a set of equations where common solutions hold--- the underlying rules of a paradigm are a statement about the relationship one finds across words or sentences.
It does not suffice, then,  to show the knowledge of the native speaker in distinguishing grammatical acceptability of isolated pairs of sentences, it is also necessary to show their ability to grasp the systems of regularities \cite{tsarfaty-etal-2020-spmrl}. 

Binary judgments privilege sentence-internal, local judgments and are inadequate to track regularities across multiple instances.   We propose to  extend, on the one hand,  the datasets to contrastive collections of sentences where the linguistic phenomenon under scrutiny can create a systematic pattern across different forms, and, on the other hand, to extend grammaticality judgment  evaluation to paradigm-based evaluation.

\begin{figure}[h]
    \centering
    \includegraphics[width=\linewidth]{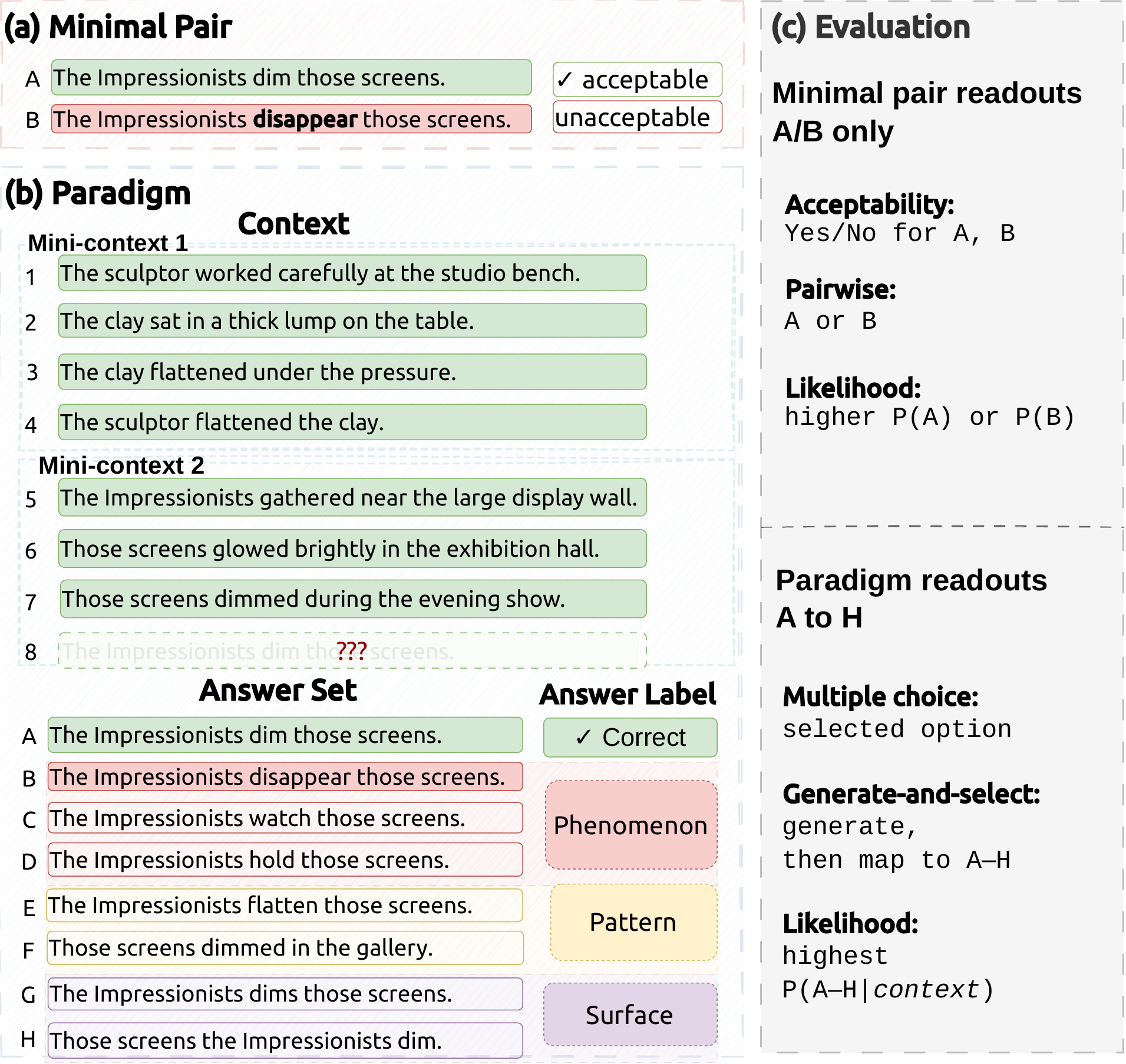}
\caption{
A BLM paradigm instance for the causative alternation, instantiated from a BLiMP minimal pair.
Panel (a) shows the original acceptable and unacceptable seed sentences.
Panel (b) expands the seed pair into a structured context and an eight-candidate answer set with typed labels.
Panel (c) shows the evaluation protocols used: acceptability judgment, pairwise choice, and likelihood scoring for the seed minimal pair, and multiple choice, generate-and-select, and likelihood scoring for the paradigm.
}

    \label{fig:BLM-causative}
\end{figure}

We use an adaptation of a pattern-structured task, the Blackbird Language Matrices (BLMs) framework,  whose formal specifications are defined in ~\citet{
merlo2023}. This task requires models to complete a structured context. Each BLM comprises a context and an answer set. The context  presents many grammatical sentences that extensionally demonstrate a consistent paradigm pattern, followed by a query position. The answers include one correct completion of the paradigm and  systematic distractors across various error types. This error space lets us infer what kind of knowledge is missing or misapplied when a model makes a mistake.
Figure~\ref{fig:BLM-causative} shows the example of a BLM for the causative alternation. 

We evaluate the robustness and the properties of our paradigm-based approach in evaluating linguistic competence in LLMs.
The comparison between binary judgments and paradigm-based judgements explores, first, the diagnostic power of these two methods, and then verifies the factors contributing to the greater diagnostic power of paradigms.
 To set up controlled comparisons at scale,
we create data automatically, transforming minimal pairs into pattern-structured tasks. %
We apply this process to the large-scale benchmark of minimal pairs BLiMP \cite{warstadt-etal-2020-blimp-benchmark}.

The first question we ask concerns the diagnostic power of paradigm-based approaches compared to binary judgments (RQ1):
\textit{Do pattern-structured tasks provide more diagnostic information than binary judgments?}  In answer to this question, we show that 
across the 67 linguistic phenomena in BLiMP, pattern-structured tasks separate models where minimal-pair accuracy saturates.%

Having established that the distribution of accuracy results of paradigm-based models is more informative than binary judgments, we investigate the sources of this power. We study  \textit{the usefulness of multiple contrastive errors and error types} in structure-based tasks and the stability of the results (RQ2). %
We find that multiple types of errors provide useful differentiation across models, otherwise masked by binary judgements and, aggregating errors over our error space, that they reveal the different ``error signatures'' (distribution of error types) of the  model.

Beside producing a multi-dimensional space of errors, introducing pattern-based evaluation also creates several possible ways of solving the problem. We explore two such methods, modelling language comprehension and language production: multiple choice selection or generate-and-select processes, respectively. %
Our third research question (RQ3) then is 
\textit{ How do evaluation settings shape what we learn about linguistic competence?} 
We find, on the one hand,  that the accuracy ranks by phenomena show moderate correlation between selection and generate–and–select, yet absolute accuracies diverge substantially, and error families shift. On the other hand, task non-compliance errors (that is, system errors) vary by architecture and problem-solving setup, showing that the capacity to follow instructions is an orthogonal factor to accuracy, that should be reported separately.

Finally, we compare zero to one to few-shot learning to explore \textit{how informative different examples are in these settings, and whether changes depend on evaluation settings or pattern organisation} (RQ4). In answer to this fourth research question, we find that few-shot learning improves performance unevenly across pattern categories and evaluation setups.

Methodologically, our contribution (i) aims to advance evaluation practice,  based on a new task with richer structure than minimal pairs and (ii) provides a new, fully open data resource. We provide a principled way to turn minimal pairs into pattern-structured probes with an explicit error space, enabling finer-grained analyses at scale. BLiMP-style acceptability judgments provide a baseline, while our tasks  provide complementary diagnostics.
Taken together, our analyses support the view that linguistic competence in LLMs is multi-dimensional. Binary acceptability remains a valuable baseline, but a fuller picture emerges when evaluation treats competence as a distributed profile measured across pattern structure and  error family.

\section{B2P: From Binary Pairs to Paradigms}
\label{sec:pipeline}

\begin{figure}
    \centering
\includegraphics[width=0.85\linewidth]{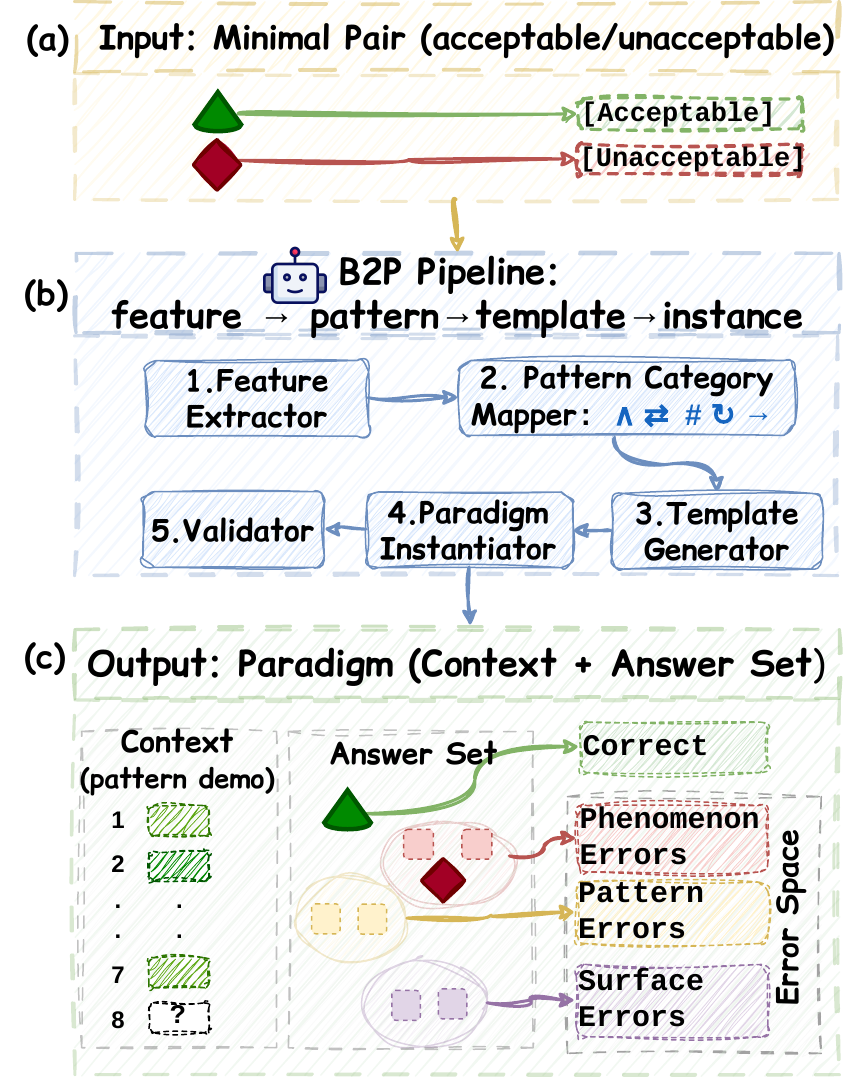}
    \caption{The B2P pipeline.
    The input is a minimal pair with stable acceptable and unacceptable labels (a).
    Five automatic stages (b) transform it 
    into a paradigm instance (c).
    }
    \label{fig:B2P-flowchart}
\end{figure}

We create paradigm instances by expanding  binary minimal pairs. The protocol used to reach this augmentation assumes only stable acceptability labels and seed sentence pairs. %
The pipeline has five stages, each automated by an LLM: feature extraction, %
pattern-type mapping, %
template generation, %
instantiation, %
and validation (Figure~\ref{fig:B2P-flowchart}).%
\footnote{The pipeline produces intermediate artefacts that we release with the data (\datarelease{}).}

\paragraph{Feature extraction}
\label{sec:features}
Feature extraction converts a phenomenon's evidence into a compact record. The input consists in the phenomenon identifier, its field label, and a small witness set of minimal pairs sampled from the source collection. The output is a typed bundle of core components, constraints ranked by importance, error types, granularity (word, phrase, clause, or sentence level), and contrast dimensions.
Constraints and error types determine the template's rule system, granularity affects the shape of the pattern matrix, and contrast dimensions guide the design of the distractors. Table~\ref{tab:zoom_features} shows an example record, for the causative alternation.

\begin{figure}[]
\centering
\resizebox{\columnwidth}{!}{%
\begin{tabular}{@{}ll@{}}
\toprule
\multicolumn{2}{c}{\textbf{Feature card: causative}}                 \\ \midrule
Core components      & \begin{tabular}[c]{@{}l@{}}agent (causer); patient (affected); \\ change-of-state predicate\end{tabular}                         \\\cline{2-2}
Constraints          & \begin{tabular}[c]{@{}l@{}}primary: verb encodes external causation; \\ patient undergoes state change\end{tabular}              \\
                 & secondary: subject is initiator of change         \\\cline{2-2}
Error types          & \begin{tabular}[c]{@{}l@{}}non-causative verb; no state change; \\ agent lacks control\end{tabular}                              \\\cline{2-2}
Granularity      & word                                              \\\cline{2-2}
Contrast dimensions  & \begin{tabular}[c]{@{}l@{}}verb semantics (causative vs.\ non-causative); \\ patient role (affected vs.\ unchanged)\end{tabular} \\\cline{2-2}
Pattern features & agent–patient dependency; state-change entailment \\ \bottomrule
\end{tabular}%
}
\caption{Features extracted for causatives.}
\label{tab:zoom_features}
\end{figure}

\begin{figure*}[]
\small
\begin{tabular}{p{2.6cm}p{6cm}p{6cm}}
\toprule
\textbf{RPM pattern} &
  \textbf{Linguistic analogue} &
  \textbf{Example phenomenon and contrast} \\ \midrule
Attribute variation &
  A categorical attribute changes while roles remain fixed;  the pattern tests the \emph{choice} of a value rather than its position.
&
Causative vs.\ non-causative predicate (\textit{melt} vs.\ \textit{appear})  within the same Agent–Patient frame.
\\
Logical operations &
  Well-formedness depends on a licensing or categorical condition  that is satisfied or not; the pattern tracks on/off status.
  &
NPI licensing satisfied vs.\ violated; selectional/agreement requirement met vs.\ broken.
\\
Progression (graded change) &
The pattern stages a monotonic change  in a phenomenon's feature.
&
Tense/aspect staging (present → past → perfect) or  feature stacking across rows.
\\
Distribution  (position/domain) &
  The pattern encodes positional or scope locality, where an item is acceptable only within a licensing environment.
  &
  Filler–gap locality (islands), binding/scope domains, %
  polarity-licensing zones.
  \\
Systematicity (rule uniformity) &
A single rule holds uniformly across varied lexical fillers;  the pattern tests generalisation beyond specific items.
&
  Subject–verb agreement across different subjects  and noun classes (rule applies regardless of lexical choice).
\\ \bottomrule
\end{tabular}%
\caption{RPMs organisational patterns and the corresponding linguistic version.}
\label{tab:rpm_language_analogy}
\end{figure*}

\begin{figure}[]
\centering
\scriptsize
\begin{tabular}{p{1.2cm}p{5.5cm}}
\toprule
\multicolumn{2}{c}{\textbf{RPM mapping: causative}} \\ \midrule
Primary      & Attribute Variation                  \\\cline{2-2}
Secondary    & Logical Operations; Systematicity    \\\cline{2-2}
Scores &
  Logical Operations:8; Attribute Variation:9; Progression:6; Distribution:7; Systematicity:8
\\\cline{2-2}
Adapted  operations &
  state-change transformation; causal role assignment; causative verb selection; agent control verification\\\cline{2-2}
Rationale &
  Transformational relation between agent, patient,  and state change fits Attribute Variation;  constraint satisfaction provides Logical Operations;  uniform rule application supports Systematicity.\\
  \bottomrule
\end{tabular}%
\caption{The RPM mapping driving template design.}
\label{tab:zoom_rpm}
\end{figure}

\paragraph{Pattern-type mapping}
\label{sec:rpm}
Different phenomena benefit from different paradigm layouts. The BLM framework is inspired by Raven Progressive Matrices (RPMs; \citealp{raven1938}), originally defined for visual stimuli. 
Five organisational patterns are adapted from RPMs to linguistic paradigms: Attribute Variation, Logical Operations, Distribution, Systematicity, and Progression, as described in more detail in Figure~\ref{tab:rpm_language_analogy}. %
The mapping determines which paradigm layout will be associated with a given phenomenon and the template that will realise it, it also constrains which operations it may use, so that the paradigm structure reflects the linguistic organisation of the phenomenon.

To calculate this mapping automatically, a scorer model assigns a 0--10 alignment score matching  every pattern type to each phenomenon's feature record. The highest score determines the primary pattern type, and any category within $\delta{=}2$ is secondary. 
Figure~\ref{tab:zoom_rpm} shows the mapping for causatives, and the full map from phenomenon to pattern type appears in Appendix~\ref{app:full_results}, Figure \ref{tab:uid_rpm_mapping}.
This scoring preserves mixed cases. For example, causative maps primarily to Attribute Variation (the agent-patient relation holds, while verb and patient attributes change) and secondarily to Logical Operations (a verb is either causative or not).

\paragraph{Template generation}
\label{sec:templates}

The paradigm layout is then realised in a template. For each phenomenon, a template specifies the organisation of the context, the operations that connect its sentences, and the structure of the answer set. 
Templates abstract away from lexical content, so that multiple instances share one underlying design. 

Conceptually, a template declares two independent rule systems.
System~A (phenomenon rules) defines what it means to be a well-formed instance of the target phenomenon, derived from the constraints and error types of the feature record. 
It also categorises failure modes that describe specific ways in which the rule can be broken (called \textit{Phenomenon violations}). 
System~B (pattern rules) defines how the context sentences relate to each other, derived from the pattern-type mapping and the operation structure. 
\textit{Pattern violations} break System~B rules while remaining grammatical.
A third, more superficial, type of violations, \textit{surface violations}, targets general well-formedness (inflectional errors, word-order scrambles) independently of both systems. The three families of violations are orthogonal by construction.

The context forms an $N{\times}M$ matrix: $N$ operations decompose the phenomenon into facets and $M$ parallel mini-contexts provide lexical generality. 
Exactly one operation, at the final position in every mini-context, realises the canonical full-instance form. For example, for the causative alternation (Figure~\ref{fig:BLM-causative}), four sentences introduce the notion of Agent, then the notion of Patient, and then the inchoative and  the causative alternant. Two mini-contexts with different Agent-Patient-verb triples make the regularity visible. %

The template assigns each answer  to a specific violation type. 
The unacceptable seed sentence from the initial minimal pair is kept as an examples of violations of the linguistic phenomenon. The remaining phenomenon violations target distinct System~A failure modes. Pattern-violations target System~B (paradigm mixing and operation-slot substitution).
Surface-violations target well-formedness errors orthogonal to both systems.\footnote{The complete template specification is part of the data release (\datarelease{}).}

\paragraph{Task instantiation}
\label{sec:instantiation}

Templates are instantiated as natural language sentences. 
The instantiation model receives  as inputs the template, one seed minimal pair that anchors the correct completion, and a structured prompt. It produces a complete paradigm instance in a single call.
The lexical material for the final mini-context is drawn from the acceptable seed. The minimal-pair contrast is preserved: the unacceptable sentence provides one of the answers that violate the phenomenon under study  and the correct one is the correct expected solution. When the template's operations require a structurally different surface form, the canonical form may differ from the seed while preserving its content vocabulary.

The example in Figure~\ref{fig:BLM-causative} shows the result for causative pair~486 from the BLiMP benchmark \cite{warstadt-etal-2020-blimp-benchmark}. Mini-context~1 uses \textit{the sculptor, the clay, flatten}. Mini-context~2 uses seed material: \textit{the Impressionists, those screens, dim}. The three phenomenon violations substitute non-causative verbs. The two pattern violations mix mini-context material or substitute an inchoative at the causative position. The two surface violations introduce inflectional and word-order errors.

\paragraph{Automatic and Human Validation}
\label{sec:validation}

Every generated instance passes through automatic checks and, for a stratified sample, human validation.  The procedure is described in the next section applied to BLiMP, and in more detail in Appendix B.
Inter-annotator agreement is measured by Cohen's $\kappa$ on binary dimensions and linearly weighted $\kappa$ on scales.\footnote{Annotation guidelines and the questionnaire are part of the data release (\datarelease{}).}

\section{BLM-BLiMP: Applying B2P to English}
\label{sec:application}

We apply the generic pipeline B2P to the dataset of binary pairs BLiMP \citep{warstadt-etal-2020-blimp-benchmark}, covering 67~English phenomena across morphology, syntax, and the syntax-semantics interface. Prior work had introduced the BLM task framework on hand-crafted instances for a single phenomenon \citep{merlo2023-Clicit,samo-etal-2023-blm,jiang-etal-2024-blm}. The present resource is generated automatically 
and is filtered by automatic and human validation.

\paragraph{Design choices.}
The context and answer set consists of eight sentences each (yielding a chance accuracy of 12.5\%). 
These eight answers are organised and described above, in Figure     \ref{fig:BLM-causative}.

\paragraph{Generation and validation.}
We generate 100~candidates per phenomenon (6700~total) with \texttt{Claude~Sonnet~4.6}, and use \texttt{Claude~Opus~4.6} for regeneration. (Model identifiers and settings can be found in Appendix~\ref{app:eval:datagen}.) 
The first-pass validator accepts 5530 instances (82.5\%). The dominant failure is distractor-context collision, where a generated candidate is the same as one of the eight context sentences. %
The combined acceptance reaches 6369 instances (95.1\%).
The median per-phenomenon rate is 99\% and 56 of 67 phenomena exceed 90\%.

\paragraph{Human validation}
\setlength{\tabcolsep}{5pt}
\begin{table}[t]
\centering\small
\setlength{\tabcolsep}{4pt}
\begin{tabular}{lrrrcc}
\toprule
& \textbf{A\%} & \textbf{B\%} & \multicolumn{1}{c}{\textbf{Agr\%}} & \multicolumn{1}{c}{$\kappa$} & \multicolumn{1}{c}{AC$_1$}\\
\midrule
  Q0 & 91.8 & 99.3 & 91.0 & -0.014 & 0.902 \\
\addlinespace
  Q1 & 95.5 & 91.8 & 94.8 & 0.563 & 0.941 \\
  Q2 & 94.8 & 91.8 & 92.5 & 0.407 & 0.915 \\
  Q3 & 100.0 & 96.3 & 96.3 & 0.000 & 0.961 \\
  Q4 & 86.6 & 88.1 & 89.6 & 0.529 & 0.866 \\
  Q5 & 81.3 & 86.6 & 87.3 & 0.531 & 0.826 \\
  Q6 & 96.3 & 94.0 & 91.8 & 0.113 & 0.910 \\
  Q7 & 98.5 & 97.8 & 97.8 & 0.389 & 0.977 \\
  Q8 & 100.0 & 95.5 & 95.5 & 0.000 & 0.953 \\
  Q9 & 99.3 & 89.6 & 88.8 & -0.014 & 0.875 \\
\midrule
\multicolumn{3}{c}{Pooled Q1--Q9}  & & 0.398 & \textbf{0.917} \\
\multicolumn{3}{c}{\quad 95\% CI on $\kappa$}  & & [0.3, 0.49] & \\
\midrule
  Q10 & 4.07 & 2.94 & & \textbf{0.166} & [0.10, 0.24] \\
  Q11 & 3.75 & 4.18 & & \textbf{0.232} & [0.13, 0.33] \\
\bottomrule
\end{tabular}
  \caption{Inter-annotator agreement (merged validation, 134 instances, 67 phenomena). For binary questions, we show acceptance rate by annotator (A, B) percent agreement, Cohen's $\kappa$, Gwet's AC$_1$. For judgments on a scale, we show the mean by annotator and the weighted $\kappa$.}
\label{tab:val-perquestion-onecol}
\end{table}

Validation was done in two steps and a final discussion phase.  
Each round begins with a joint calibration phase. 
Calibration instances are excluded from all reported results.
Two annotators participate in both rounds: one near-native author who was not involved in template design or data generation, and one near-native external researcher. Neither sees the other's responses during independent annotation.

\paragraph{Questions}
Each instance is evaluated on ten binary checks and two five-point scales. 
Some checks concern stand-alone acceptability of each sentence (Q1, Q6, Q7). %
Other checks concern the validity of the sentences as examples of the target linguistic phenomenon (Q3, Q4, Q5). %
Some checks validate some ill-formedness of the distractors, ill-formed by design (Q8, Q9). Moreover, 
Q0 asks whether the context provides an overall pattern relevant to the phenomenon. Q2 verifies that the correct answer is uniquely the best continuation. 
The two five-point scale questions (Q10 and Q11) measure naturalness and pattern visibility. 
In the result, Q0 is reported separately from the composites. We consider that the core composite requires both annotators to assess Q1, Q2, and Q3 positively. The full composite requires validation of Q1 through Q9 for both annotators.%

\paragraph{Results}
\label{app:val-r1}

Round 1 evaluates 134 instances (two per phenomenon, 67 phenomena).
The core composite is validated for 80 of 134 instances; the full composite for 41. At the phenomenon level, the core is validated for 32 phenomena  on both instances, 16 on one, and 19 on neither.  The full failure taxonomy is reported in Appendix \ref{app:val-protocol}.

\label{app:val-r2}

The nineteen problematic cases (and also two to compare consistency of annotators across rounds) were regenerated and revalidated, so that round 2 evaluates 42 instances across 21 phenomena.
Thirty-eight of the 42 instances pass for the core questions (90.5\%); thirty-five for the full composite (83.3\%). Q0 is validated for 40 of 42 (95.2\%). Q3 and Q8 are validated at  100\%.

Merged final results are shown in Table \ref{tab:val-perquestion-onecol}. They  reach validation scores between 81\% and 100\% and an inter-annotator agreement $AC_1$ of 0.917. The table also shows results by question. 
All details of the validation protocol, disaggregated results for intermediate steps, per-question agreement tables, per-phenomenon breakdowns appear in Appendix~\ref{app:validation}.

\section{Experimental Setup}
\label{sec:method}
\begin{table*}[ht!]
\centering
\includegraphics[width=0.9\linewidth]{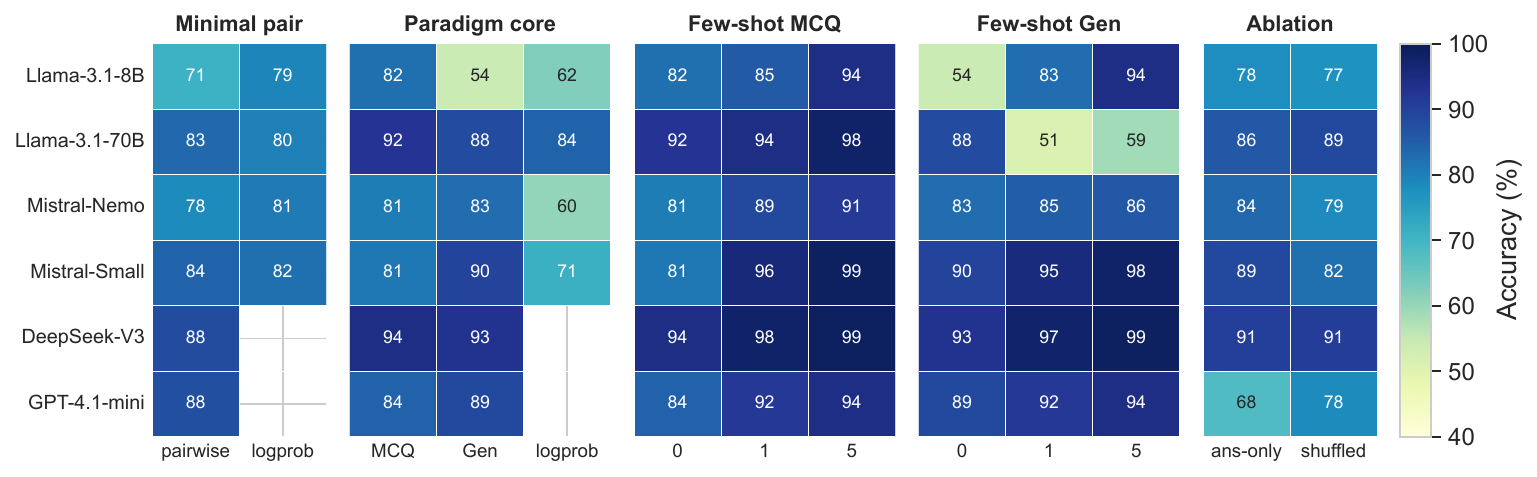}
\caption{
Mean accuracy by model across conditions, grouped into minimal-pair (BLiMP) baselines, the paradigm (BLM) core formats, the few-shot conditions for both multiple-choice and generate-and-select, and two ablations. Blank cells mark conditions under which a model was  not tested.}
\label{fig:rq1_heatmap}
\end{table*}

\paragraph{Data} 

From the generated data,  for all 67 phenomena, we sample up to 50 test instances and a separate set of few-shot examples. The data used for the baselines consists of those original BLiMP seed pairs that are included in the test data.

\paragraph{Evaluation settings}
We evaluate each model on a paradigm instance in one of two prompt settings.
In the \emph{multiple-choice} setting the model receives the context and eight labelled candidates and selects the one that best completes the paradigm.
In the \emph{generate-and-select} setting the model first generates a completion for the query position, then selects the closest of the eight candidates. (Exact prompts and response-extraction rules are in Appendix~\ref{app:prompts}.)
We use these settings to separate recognition from production: the multiple-choice setting tests selection among given options, while generate-and-select adds a production step before selection.

\paragraph{Likelihood scoring}
We also score both formats by likelihood, with no instruction prompt.
For a paradigm instance, first, we score each candidate answer by their  log-likelihood, conditioned on the context, normalised  by token and, then, select the highest.
For a minimal pair we score the two sentences in isolation and count the model's answer correct when it prefers the acceptable one. This is the standard BLiMP method.

\paragraph{Models}
We evaluate six instruction-tuned models from four families: Llama, Mistral, DeepSeek, and GPT.%
\footnote{
\textsc{
Llama-3.1-8B-Instruct,
Llama-3.1-70B-Instruct,
Mistral-Nemo-Instruct-2407,
Mistral-Small-24B-Instruct-2501,
DeepSeek-V3-0324,
gpt-4.1-mini-2025-04-14.
}
\textsc{DeepSeek-V3-0324} and \textsc{GPT-4.1-mini} are scored only in the prompt settings. Model identifiers and decoding settings are in Appendix~\ref{app:repro}.
}
We test three few-shot conditions, $k\in\{0,1,5\}$, drawing exemplars from the first $k=1$ or $k=5$ held-out instances of each phenomenon.
All decoding is deterministic (temperature $0$).
We run three independent runs per condition and report means with $95\%$ bootstrap confidence intervals ($2000$ resamples).

\paragraph{Baselines}
We compare the paradigm task against binary acceptability on the same linguistic content, using the acceptable and unacceptable sentences embedded in each paradigm instance.
We use three binary baselines: a prompted pairwise choice between the two sentences, a prompted acceptability judgment of each sentence, following~\citet{ide2024make}, and likelihood scoring of the pair.
Accuracy on a binary baseline is the proportion of correct judgments; accuracy on the paradigm task is the proportion of instances where the model selects the correct completion.
The two formats therefore differ only in structural presentation, not in linguistic content.

\paragraph{Metrics}
We measure \emph{discrimination} as the variance of accuracy across models for a phenomenon, which quantifies how well a task separates models.
We measure the diagnostic value of the typed answer space as \emph{diagnostic gain}, the product of a model's error rate and the normalised entropy of its errors over the three violation types.
We report \emph{compliance}, the proportion of valid responses, separately from accuracy, since the capacity to follow the output format is orthogonal to linguistic competence; non-compliant responses are excluded from the calculation of accuracy.\footnote{Formal definitions of discrimination, diagnostic gain, few-shot gain, rank correlation, and uncertainty appear in Appendix~\ref{app:metrics}.}

\section{Results and Discussion}

The overall accuracies by model, by task and by experimental settings are reported in Table  \ref{fig:rq1_heatmap}. These results show that, overall, the performance is high, but not visibly different across models. High performance is informative as it indicates that the task has been learnt and error analysis is meaningful, but to separate model performances, a  finer-grained investigation is needed. In the next sections, we provide  analyses of the individual performances by linguistic phenomenon (RQ1), by  error distribution and diagnostic gain (RQ2), by response generation format (RQ3) and of the effects of the in-context demonstrations (RQ4).

\subsection{Model separation (RQ1)}\label{sec:rq1}

We compare the paradigm task to the binary baselines from which it is derived by asking how far it separates models.
We measure separation by \emph{discrimination}, as follows: for a phenomenon $p$ evaluated by models $M=\{m_1,\dots,m_k\}$, discrimination is the variance of accuracy across models,
\begin{equation}
D(p) = \mathrm{Var}\big(\{A(m_i, p) \mid m_i \in M\}\big).
\label{eq:rq1:discrimination}
\end{equation}

High variance means the phenomenon separates strong from weak systems; low variance means the models behave alike, whether because the phenomenon is at ceiling, at floor, or simply uniform.
Unlike mean accuracy across models, which reflects difficulty of the linguistic phenomenon, variance reflects discriminative power.
We compare the paradigm task against three binary baselines on the same phenomena and the same models: prompted pairwise choice, prompted acceptability judgment, and likelihood scoring. Only comparisons on a matched set of models are used for inference.%
\footnote{The likelihood comparison is run on the two Llama models and the two Mistral models.
We report raw discrimination as the primary measure and chance-corrected discrimination as a robustness check, since the formats differ in chance baseline.}

\begin{figure*}[ht!]
\centering
\begin{subfigure}[t]{0.3\textwidth}
  \includegraphics[width=\linewidth]{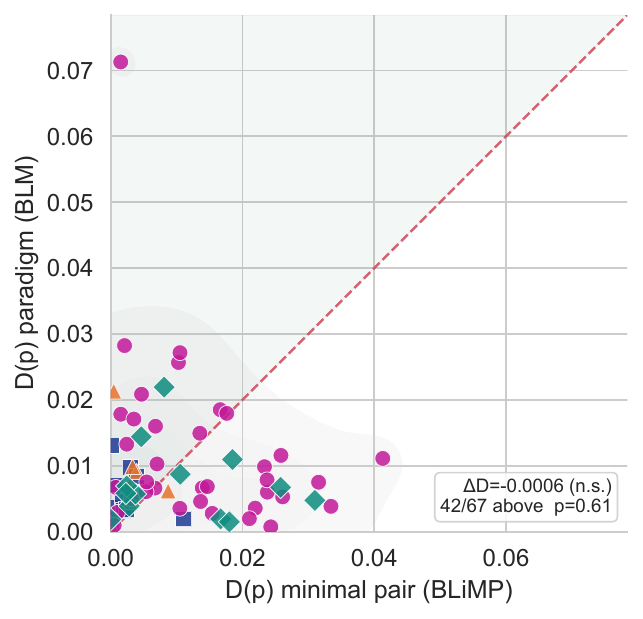}
  \caption{Paradigm (BLM) vs Minimal Pair (BLiMP) pairwise (6 models)}
  \label{fig:rq1_disc-pairwise}
\end{subfigure}\hfill
\begin{subfigure}[t]{0.3\textwidth}
  \includegraphics[width=\linewidth]{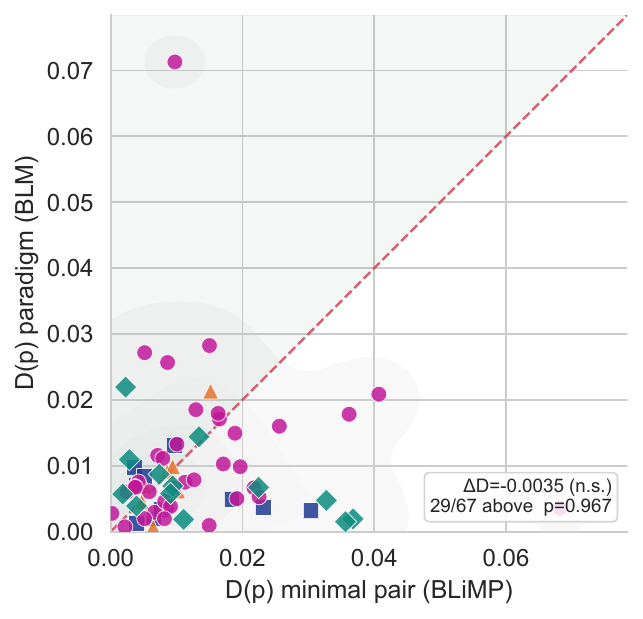}
  \caption{Paradigm (BLM) vs Minimal Pair (BLiMP) acceptability (6 models)}
  \label{fig:rq1_disc-acceptability}
\end{subfigure}\hfill
\begin{subfigure}[t]{0.3\textwidth}
  \includegraphics[width=\linewidth]{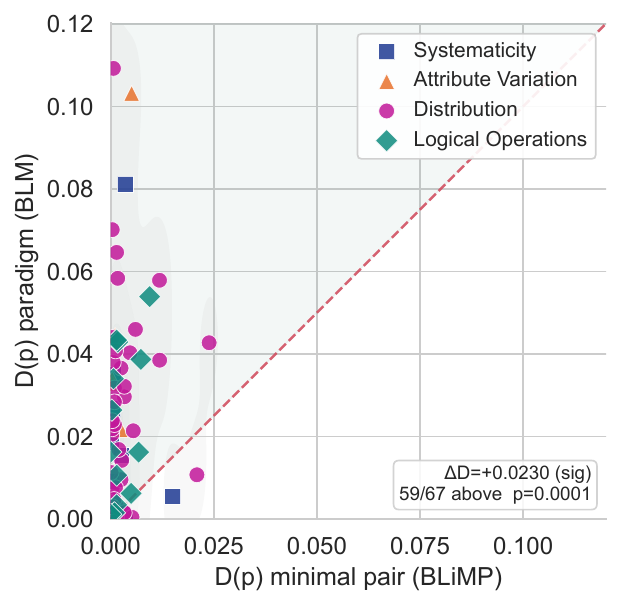}
  \caption{Paradigm (BLM) vs Minimal Pair (BLiMP) logprob (4 models, matched)}
  \label{fig:rq1_disc-logprob}
\end{subfigure}\hfill
\caption{Per-phenomenon discrimination $D$, paradigm (y) against minimal pair (x). Each point is a phenomenon, coloured and shaped by its RPM category. The shaded contours show the density of points, and the lightly tinted triangle above the diagonal marks the region where the paradigm separates the models more.
Points below the floor of the zoomed range are clipped.}
\label{fig:rq1_scatter}
\end{figure*}

Figure \ref{fig:rq1_scatter} shows the results.
The paradigm task's ability to discriminate models matches that of prompted pairwise choice (Figure~\ref{fig:rq1_disc-pairwise})  ($\Delta D = -0.001$, permutation $p = 0.61$) and is close to prompted acceptability judgments (Figure~\ref{fig:rq1_disc-acceptability}), which has the highest raw discrimination of the three baselines ($D = 0.013$) at a mean accuracy of $0.48$. 

Under likelihood scoring ---a measure that has been shown to better reflect the internal grammatical competence of the models \cite{hu-etal-2026-string}--- the paradigm task separates models more than the minimal pair (Figure~\ref{fig:rq1_disc-logprob}).
On the four models evaluated with likelihood scoring, paradigm discrimination exceeds minimal-pair discrimination ($\Delta D = 0.023$, 95\% CI $[0.018, 0.029]$, permutation $p < 0.001$, $r = 0.79$), and the advantage holds under chance-corrected discrimination ($\Delta D_{\text{norm}} = 0.022$, $p < 10^{-6}$).
The paradigm task  benefits from the surrounding context in scoring each candidate, while the minimal pair has no context. The likelihood advantage reflects this difference between the two formats.

Binary judgments compress variance at the extremes: when models cluster near ceiling or floor, the single acceptable-versus-unacceptable contrast has little room to separate them.
The paradigm task instead requires sustained coherence.
A model must track a systematic transformation across context sentences and then choose among minimally contrasting candidates.
A model may judge an isolated sentence correctly yet fail to follow how, for example, agent roles alternate across a causative paradigm; conversely, it may recognise the organisation of the paradigm while making a local grammatical error.
These two demands, local correctness and global coherence, make models vary along dimensions the binary contrast holds fixed.

Model separation tells us that the BLM tasks are solvable and that they discriminate at least as well as the baselines from which they are derived, and better under likelihood scoring.
The paradigm format contributes a typed account of how models fail, which we investigate in detail in the next section.

\subsection{Structure in the error space (RQ2)}\label{sec:rq2}

A wrong choice in the paradigm task names the type of failure, as a phenomenon, pattern, or surface violation (as defined above).
A binary judgment collapses all three into one outcome. 
When the distribution of errors over these three types varies by model and phenomenon, the typed space carries diagnostic structure: it shows how a model fails, not only whether it fails.
This structure is a property of the task itself, measured within the paradigm.

We summarise the typed error space of a model on a phenomenon with one number.
Let $e(m,p)$ be the model's error rate on phenomenon $p$, computed on scored responses.\footnote{Non-compliant responses are excluded; they reflect a failure to follow the output format rather than a grammatical error, and are reported separately as compliance (Section~\ref{sec:rq3}). A model that declines to answer produces no error to type.}
Let $q_{\text{phen}}, q_{\text{pat}}, q_{\text{surf}}$ be the proportions of those errors that are phenomenon, pattern, and surface violations.
The normalised entropy of that distribution, $H(q_{\text{phen}}, q_{\text{pat}}, q_{\text{surf}})/\log 3$,
measures how evenly the errors spread across the three types. This metric has value one when the three types are equally frequent and zero when all errors fall in a single type.
The diagnostic gain is the product of how often the model makes mistakes and how evenly those errors spread.
\begin{equation}
G(m,p) \;=\; e(m,p)\cdot \frac{H(q_{\text{phen}}, q_{\text{pat}}, q_{\text{surf}})}{\log 3}.
\end{equation}

$G$ is near zero when errors are rare or concentrated in one type, and is large only when a model often makes mistakes and its errors are spread across the typed space.%
\footnote{The original minimal-pair unacceptable sentence is one candidate in the answer set; for the diagnostic-gain calculation we group it with phenomenon violations, since it breaks the grammatical constraint under test.
In the response-composition figure, we show it separately as a seed violation where that is informative. }

\begin{figure}[ht!]
    \centering
    \includegraphics[width=0.9\linewidth]{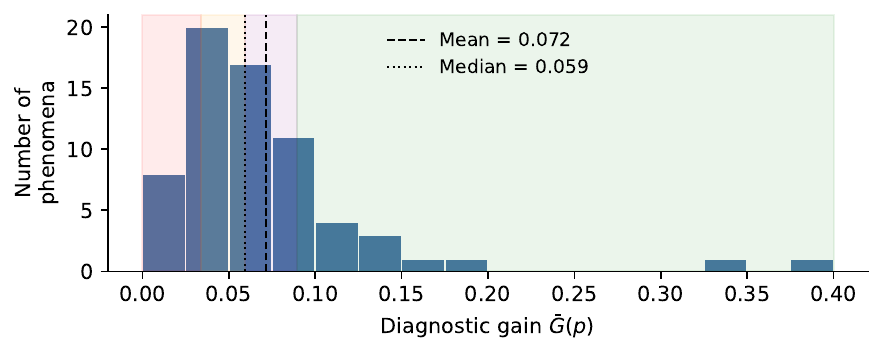}
    \caption{Distribution of mean diagnostic gain $\overline{G}(p)$ across the 67
phenomena.
}
    \label{fig:rq2_hist}
\end{figure}

Averaged over models, diagnostic gain varies widely across phenomena (Figure~\ref{fig:rq2_hist}).
The distribution is right-skewed (mean $0.072$ and median $0.059$); most phenomena support only modest typed structure, and a minority in the right tail support much more.

\begin{figure}[ht!]
    \centering
    \includegraphics[width=0.8\linewidth]{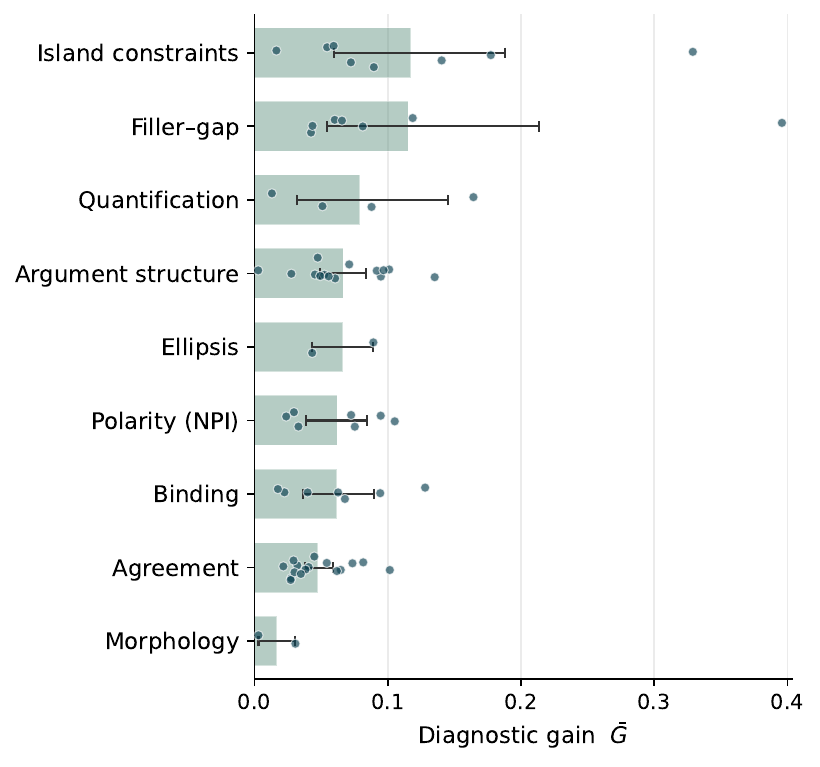}
    \caption{Mean diagnostic gain $\overline{G}$ by linguistic category, with bootstrap 95\% confidence intervals. %
    Points overlaid on each bar are the per-phenomenon values within the category. The full table appears in the appendix (Table~\ref{tab:gd_category_full}).}
    \label{fig:rq2_gain_cat}
\end{figure}

The phenomena in that tail are the structurally complex, long-distance cases, where a model that has not fully grasped the constraint can fail in several distinct ways at once.
Figure~\ref{fig:rq2_gain_cat} groups phenomena by linguistic category.
Diagnostic gain is highest for island constraints ($\overline{G} = 0.12$) and filler--gap dependencies ($\overline{G} = 0.12$), and lowest for local morphology ($\overline{G} = 0.02$). %
  This ordering is expected on linguistic grounds.
Long-distance dependencies and island constraints are where grammatical competence is hardest and where a partial grasp can break along more than one axis, so errors spread across the typed space.
Agreement and morphology are different: their constraint is local and a failure is a single error, so the typed space adds little.
This ordering is less tied to the model set than the discrimination $D$ of RQ1, because it reflects how the paradigm exposes different failure types across linguistic domains rather than how far apart the particular models sit.
The exact gain values may shift with the model set, but the typed decomposition that produces them is a property of the task design.

\begin{figure}[ht!]
    \centering
    \includegraphics[width=\linewidth,trim={0 0 0 0cm},clip]{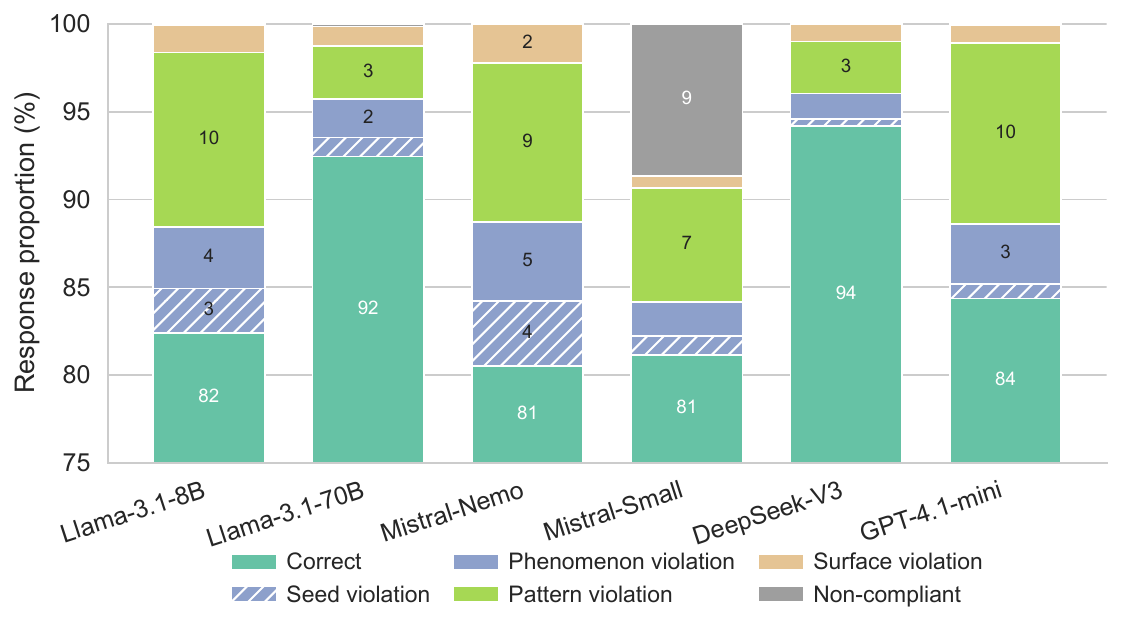}
    \caption{Response composition by model for the highest-gain phenomena. Each bar shows the proportion of responses in each category, with the vertical axis truncated at $75\%$ for clarity. }

    \label{fig:rq2_comp}
\end{figure}

The typed space also separates models by the shape of their errors, not only their error rate (Figure~\ref{fig:rq2_comp}).
Pattern violations are the most common error type for the weaker models, where they reach nine to ten percent of responses, against about three percent for the strongest models.
Within a high-gain phenomenon, models with similar accuracy can have visibly different error mixtures: some concentrate their failures in phenomenon violations, others break the pattern while keeping local acceptability, and a smaller share make surface errors.
This is the sense in which the paradigm task, unlike binary judgements,  measures competence as a profile rather than a single score.

Two controls show that the task requires the context, so the typed errors reflect the paradigm rather than the answer set alone. The results are reported in the rightmost panel of Table \ref{fig:rq1_heatmap}. 
Removing the context and leaving only the eight candidate answers lowers accuracy compared to the full task by $3.3$\% (Holm-corrected $p < 0.005$).
Keeping the context but shuffling its order, so that the sentences are present but no longer form a pattern, also lowers accuracy relative to the ordered context (a drop of $3.2$\%, Holm-corrected $p < 10^{-6}$, $r = 0.64$).
This second control shows that the ordered pattern itself carries information, beyond the presence of extra sentences.

\subsection{Effects of evaluation setting (RQ3)}\label{sec:rq3}

Different responses can be obtained from the same paradigm, depending on how the model's response is elicited.
We compare two settings over the same phenomena and candidate sets: (i) 
 multiple-choice setting asks the model to select the best continuation; (ii) 
a generate-and-select setting first asks the model to produce a continuation and then to map it to one of the  options.
We refer to these as recognition and production settings. Compared to the recognition setting, the production setting is constrained by the same candidate set, but adds an intermediate generation step and a stricter output format.

\begin{figure}[ht!]
\centering
\includegraphics[width=0.9\linewidth]{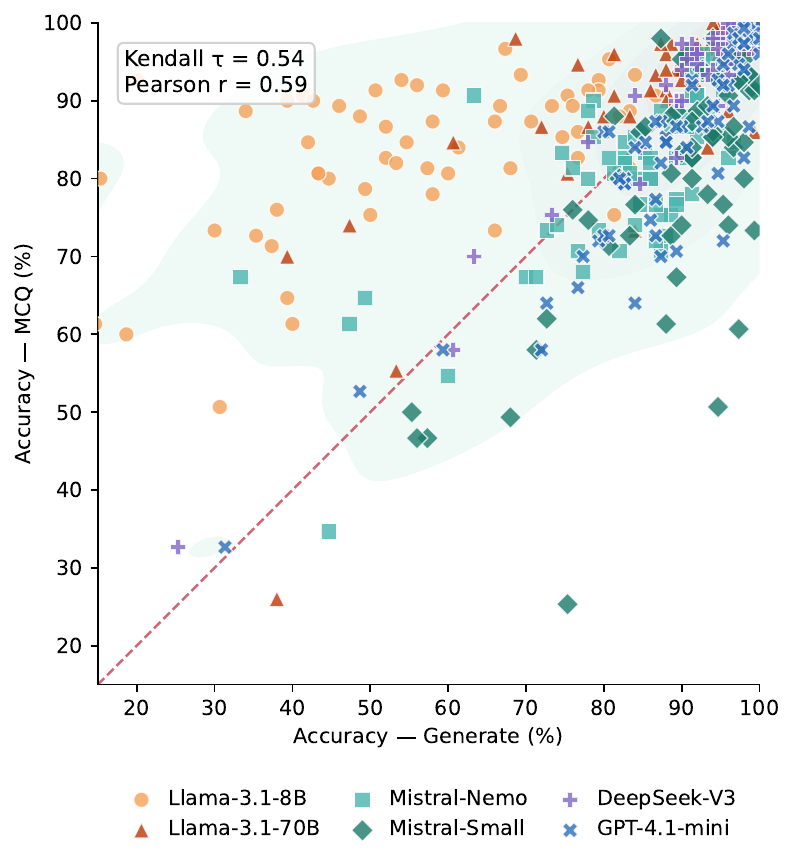}
\caption{Accuracy by phenomenon under multiple-choice (vertical axis) and generate-and-select (horizontal axis). The axes are zoomed to the data range. Points above the diagonal are phenomena where multiple-choice accuracy is higher.}

\label{fig:rq3_scatter}
\end{figure}
The aggregated results were shown in the third and fourth panels of Table \ref{fig:rq1_heatmap}. Figure \ref{fig:rq3_scatter} shows the comparative results.  Across phenomena, recognition and production accuracies resemble each other,  and recognition is modestly higher (mean difference $3.0$\%, Holm-corrected $p < 10^{-4}$, $r = 0.56$ over phenomenon means).\footnote{The same difference computed over an individual model--phenomenon pair is not significant ($p = 0.18$), indicating that the recognition advantage is valid only on average.}
The gap is small because both formats read the same paradigm; it is positive because production requires generating a candidate before selection, which recognition does not.
The typed error space makes such differences inspectable: a change of setting can affect not only accuracy but also whether a failure appears as a typed error or as non-compliance.

For the four models tested with likelihood scoring (the two Llamas and two Mistrals), prompted selection scores about fifteen points higher than likelihood ranking of the same candidates (mean difference $14.5$ points, Holm-corrected $p < 10^{-6}$, $r = 0.67$).
The accuracy gap shows that the way the answer is elicited can substantially change performance on the paradigm task.

\subsection{In-context demonstrations (RQ4)}\label{sec:rq4}

Binary judgements are usually collected without in-context examples, so they reflect a model's prior knowledge of the phenomenon.
We ask how demonstrations change the picture, comparing zero, one, and five shots in both the recognition and production settings.

\begin{figure}[ht!]
    \centering    \includegraphics[width=0.8\linewidth]{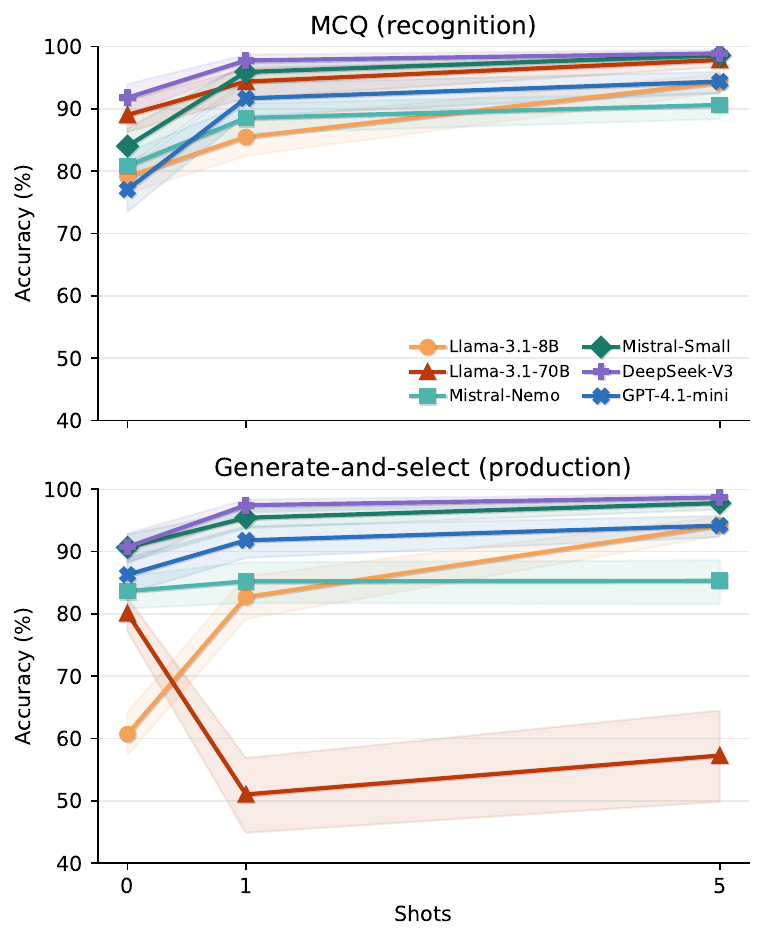}
    \caption{Accuracy by number of in-context demonstrations, for recognition
(top) and production (bottom).
Lines are model means; ribbons are 95\% confidence intervals across phenomena.}
    \label{fig:rq4_curves}
\end{figure}

As shown in Figure  \ref{fig:rq4_curves}, in recognition, demonstrations help at every step: one-shot prompting increases accuracy by $6.5\%$, five shots increase accuracy by $10.0\%$  over the zero-shot baseline, both  across phenomena and across model--phenomenon pairs (Holm-corrected $p < 10^{-10}$, $r \geq 0.84$).
In production, five shots increases by  $5.5\%$  ($p < 10^{-3}$, $r = 0.46$), while a single shot does not reliably help: the one-shot production gain is significant across model--phenomenon pairs, but not across phenomenon means ($1.1\%$, $p = 0.67$ over phenomenon means), so production needs several demonstrations before any gain appears at the phenomenon level.
Most of the recognition gain arrives by the first shot and the curve flattens by the fifth.

As accuracy rises with demonstrations, the models converge.
Discrimination among the six models falls from $0.010$ at zero shots to $0.003$ at five shots.
For discriminating among models, zero-shot evaluation is the more informative setting, since it reflects prior knowledge rather than in-context adaptation.
Increasing the number of demonstrations from zero to five triggers an accuracy by coverage trade-off in Llama-3.1-70B.\footnote{
For example, Llama-3.1-70B gets $88\%$ in accuracy for zero-shot production (with $99.6\%$  compliance), but under demonstrations its compliance falls to about $54\%$ at one shot and $60\%$ at five, while its accuracy on the responses it does produce rises to $94$ and $99$\%. Coverage accuracy counts a non-compliant response as incorrect; conditional accuracy is computed over compliant responses only.
}
Llama-3.1-8B shows the opposite and more ordinary pattern: high compliance throughout and coverage equal to conditional accuracy, rising from $54\%$ to $94\%$.%

\section{General Discussion and Related Work}
\label{sec:discussion}

This paper asks: how do we investigate what LLMs have learnt about linguistic knowledge and specifically grammatical knowledge? 

Binary acceptability judgments over minimal pairs evaluate whether models prefer grammatical sentences to ungrammatical counterparts~\citep{linzen-etal-2016-assessing, warstadt2018cola,warstadt-etal-2020-blimp-benchmark}. 
The well-foundedness of the elicitation of acceptability judgments in LLMs has been questioned \cite{leivada-etal2024}. \citet{hu-etal-2026-string} address this skepticism  and  propose a formal model of sentence probability that distinguishes message from string probability. Crucially, the model can assign probabilities to the ungrammatical sentence in the minimal pair. 
Under this model, three proposed hypotheses on the space of probabilities of internal representations in LLMs are confirmed, thereby supporting the use of probabilities to investigate the internal knowledge of LLMs.
In the same vein, \citet{rakshit-etal2026} 
confirm that internally derived log-likelihood probabilities correspond to human performance in puzzle solutions, while direct interrogation of binary judgment might not.

Even if they are capable of capturing the right properties of grammaticality, binary protocols, as methods to test language models,  have been shown to face three core problems.  
First, scores hit ceiling or floor, so models appear to have the same performance even when they differ \citep{oba2024can, ettinger-etal-2023-expert, ide2024make}.  
Second, a single accuracy number hides where errors cluster across phenomena \citep{sakaguchi2020winogrande, mccoy-etal-2019-right, sinha-etal-2023-language}.  
Third, probability readouts favour the shorter member of a pair because token length drives log-likelihood \citep{ide2024make}.

To tackle these weaknesses, recent work diversifies how the binary judgment is extracted.
Prompt-based methods embed the target sentence in template or calibrates it with ``yes'' or ``no'' questions to reduce token-length bias~\citep{ide2024make}. Probing-based methods examine latent signals within the model~\citep{he-etal-2024-decoding}. 
Context-based methods test whether the model is sensitive to the content and structure of prefixes~\citep{sinha-etal-2023-language, mueller2023context}. Filtered-Corpus Training removes target constructions during training and tests the model's generalisation to indirect evidence~\citep{patil-etal-2024-filtered}.
These advances improve the reliability of the outcome, yet the output remains limited to one bit, and the results  cannot tell how models fail when several constraints interact.

Our method changes the unit of analysis. Each decision in the paradigm task yields a distribution over typed failure modes, not a single label. So the evaluation records how a model fails alongside whether it does.
This approach disperses ceiling and floor effects, exposes error profiles by phenomenon, and avoids token-length bias, since selection occurs among equipotent candidates rather than raw sentence likelihoods. This is what lets us see, within a single high-gain phenomenon, that models with similar accuracy fail in different ways: some break the target constraint, others break the pattern while keeping local acceptability.

Our multidimensional pattern-based data, moreover,  retains the power of contrastive datasets. Despite their shortcomings, contrastive data are important in evaluating and understanding the capabilities and limitations of NLP models \citep{mccoy-etal-2019-right,gardner-etal-2020-evaluating} and the sources of their results~\cite{mccoy-etal-2019-right}. %
The paradigm task maintains the controlled comparisons that make minimal pairs useful and extends it into a structure that varies systematically along several dimensions at once, in both the context and the answer set.
From a linguistic point of view, each task is the expression of a phenomenon and its system of rules, its paradigm, and the model's response to it is a profile across the phenomenon, pattern, and surface levels.
Treating competence as a profile of this kind, rather than as a single acceptability score is one of our main  methodological contributions.
The exact profiles vary with the models and phenomena, but the capacity to record them follows from the task design.

Finally, as a method to test core linguistic competences, our proposal contributes to a rich debate on what the data and tests are that should be developed to advance and measure machine intelligence. 
A useful analogue dataset in the visual world is the Abstraction and Reasoning Corpus \cite{chollet2019measure}, which, like Raven's Progressive Matrices, assesses ability through structured completion, so that a system must infer a relation from context and apply it to a missing item.
Our task shares this format but applies it to linguistic competence.
Each item is built from an established minimal-pair phenomenon, so the task links abstract pattern completion to a linguistic contrast.

\section{Conclusions}
\label{sec:conclusion}

Paradigm-based evaluation offers a richer and more informative approach to investigate the linguistic competence of language models than the standard method of binary judgements. Not only do paradigm tasks describe complex cross-sentential relations that binary judgements cannot represent, but they also provide a multi-dimensional error space that reveals the sources of the errors, when they occur. 
We demonstrate that these tasks have several advantages, as they separated models where binary baselines collapsed variance. Finer-grained analysis can indicate on what phenomena each model fails, and for what type of pattern and for what type of error. 
The recognition and production settings give a consistent picture, and in-context demonstrations raise accuracy while they reduce the separation between models. Taken together, these results show that an expanded response space recovers structure that a binary readout leaves unmeasured.

\paragraph{Data Release}

The release of our data, BLM-BLiMP, includes paradigm instances, feature records, pattern mappings, templates, and validation logs with seed-pair links. It can be found at \datarelease{}.

\section*{Acknowledgments}
We thank the action editors, Beno\^{i}t Crabb\'{e} and Dilek Hakkani-T\"{u}r, the anonymous reviewers and our colleagues Giuseppe Samo and Vivi Nastase for their helpful comments.
The support of the Swiss National Science Foundation for this work through 
the Advanced grant TMAG-1\_209426 to Paola Merlo is gratefully acknowledged.

\bibliography{custom,references,bibliography23}

@article{raven1938,
  author = {Raven, John C.},
  title = {Standardization of Progressive Matrices, 1938},
  journal = {British Journal of Medical Psychology},
  volume = {19},
  number = {1},
  pages = {137--150},
  year = {1941},
  doi = {10.1111/j.2044-8341.1941.tb00316.x}
}

@article{kastner2019templatic,
  title = {Templatic Morphology as an Emergent Property: Roots and Functional Heads in {H}ebrew},
  author = {Kastner, Itamar},
  journal = {Natural Language \& Linguistic Theory},
  volume = {37},
  number = {2},
  pages = {571--619},
  year = {2019},
  publisher = {Springer},
  doi = {10.1007/s11049-018-9419-y}
}

@inproceedings{merlo2023-Clicit,
  title = "Building Structured Synthetic Datasets: The Case of {B}lackbird {L}anguage {M}atrices ({BLM}s)",
  author = "Merlo, Paola  and
    Samo, Giuseppe  and
    Nastase, Vivi  and
    Jiang, Chunyang",
  editor = "Boschetti, Federico  and
    Lebani, Gianluca E.  and
    Magnini, Bernardo  and
    Novielli, Nicole",
  booktitle = "Proceedings of the Ninth {I}talian Conference on Computational Linguistics ({CL}i{C}-it 2023)",
  month = nov,
  year = "2023",
  address = "Venice, Italy",
  publisher = "CEUR Workshop Proceedings",
  url = "https://aclanthology.org/2023.clicit-1.36/",
  pages = "292--302",
  ISBN = "979-12-550-0084-6"
}

@inproceedings{jiang-etal-2024-blm,
  title = "{BLM}-It - Blackbird Language Matrices for {I}talian: A {CALAMITA} Challenge",
  author = "Jiang, Chunyang  and
    Samo, Giuseppe  and
    Nastase, Vivi  and
    Merlo, Paola",
  editor = "Dell'Orletta, Felice  and
    Lenci, Alessandro  and
    Montemagni, Simonetta  and
    Sprugnoli, Rachele",
  booktitle = "Proceedings of the Tenth {I}talian Conference on Computational Linguistics ({CL}i{C}-it 2024)",
  month = dec,
  year = "2024",
  address = "Pisa, Italy",
  publisher = "CEUR Workshop Proceedings",
  url = "https://aclanthology.org/2024.clicit-1.125/",
  pages = "1135--1143",
  ISBN = "979-12-210-7060-6"
}

@article{mahowald-etal2024,
title = {Dissociating language and thought in large language models},
journal = {Trends in Cognitive Sciences},
volume = {28},
number = {6},
pages = {517-540},
year = {2024},
issn = {1364-6613},
doi = {https://doi.org/10.1016/j.tics.2024.01.011},
url = {https://www.sciencedirect.com/science/article/pii/S1364661324000275},
author = {Kyle Mahowald and Anna A. Ivanova and Idan A. Blank and Nancy Kanwisher and Joshua B. Tenenbaum and Evelina Fedorenko}
}

@article{rakshit-etal2026,
    author = {Rakshit, Supantho and Hu, Jennifer and Mahowald, Kyle and Goldberg, Adele E.},
    title = {A Suite of {LM}s Comprehend Puzzle Statements as Well or Better Than Humans},
    journal = {Open Mind},
    volume = {10},
    pages = {431-440},
    year = {2026},
    month = {03},
    issn = {2470-2986},
    doi = {10.1162/OPMI.a.344},
    url = {https://doi.org/10.1162/OPMI.a.344},
    eprint = {https://direct.mit.edu/opmi/article-pdf/doi/10.1162/OPMI.a.344/2588917/opmi.a.344.pdf},
}

@article{leivada-etal2024,
    author = {Evelina Leivada and Vittoria Dentella and Fritz G\"unther},
    title = {Evaluating the Language Abilities of Large Language Models vs. Humans: Three Caveats},
    journal = {Biolinguistics},
    volume = {18},
    pages = {e14391},
    year = {2024},
    doi = {10.5964/bioling.14391},
    url = {https://doi.org/10.5964/bioling.14391}
}

@article{hu-etal-2026-string,
    title = "What Can String Probability Tell Us About Grammaticality?",
    author = "Hu, Jennifer  and
      Wilcox, Ethan Gotlieb  and
      Song, Siyuan  and
      Mahowald, Kyle  and
      Levy, Roger P.",
    journal = "Transactions of the Association for Computational Linguistics",
    volume = "14",
    year = "2026",
    address = "Cambridge, MA",
    publisher = "MIT Press",
    url = "https://aclanthology.org/2026.tacl-1.7/",
    doi = "10.1162/tacl.a.611",
    pages = "124--146"
}

@article{merlo2023,
    author = {Merlo, Paola},
    title = {Blackbird language matrices {(BLM)}, a new task for rule-like generalization  in neural networks: Motivations and Formal Specifications},
    journal = {arXiv preprint arXiv:2306.11444v1},
    year = {2023},
      doi = {10.48550/arXiv.2306.11444},
  url = {https://doi.org/10.48550/arXiv.2306.11444},
    }

@book{matthews1991,
    author={Matthews, Peter H.},
    title= {Morphology},
    edition = {Second},
    publisher ={Cambridge University Press},
    address = {Cambridge},
    year= 1991,
    doi = {10.1017/CBO9781139166485}
}

@inproceedings{tsarfaty-etal-2020-spmrl,
    title = "From {SPMRL} to {NMRL}: What Did We Learn (and Unlearn) in a Decade of Parsing Morphologically-Rich Languages ({MRL}s)?",
    author = "Tsarfaty, Reut  and
      Bareket, Dan  and
      Klein, Stav  and
      Seker, Amit",
    editor = "Jurafsky, Dan  and
      Chai, Joyce  and
      Schluter, Natalie  and
      Tetreault, Joel",
    booktitle = "Proceedings of the 58th Annual Meeting of the Association for Computational Linguistics",
    month = jul,
    year = "2020",
    address = "Online",
    publisher = "Association for Computational Linguistics",
    url = "https://aclanthology.org/2020.acl-main.660/",
    doi = "10.18653/v1/2020.acl-main.660",
    pages = "7396--7408"
}

@inproceedings{rapp-2002-computation,
    title = "The Computation of Word Associations: Comparing Syntagmatic and Paradigmatic Approaches",
    author = "Rapp, Reinhard",
    booktitle = "{COLING} 2002: The 19th International Conference on Computational Linguistics",
    year = "2002",
    url = "https://aclanthology.org/C02-1007/"
}

@inproceedings{someya-etal-2024-jcola,
    title = "{JC}o{LA}: {J}apanese Corpus of Linguistic Acceptability",
    author = "Someya, Taiga  and
      Sugimoto, Yushi  and
      Oseki, Yohei",
    editor = "Calzolari, Nicoletta  and
      Kan, Min-Yen  and
      Hoste, Veronique  and
      Lenci, Alessandro  and
      Sakti, Sakriani  and
      Xue, Nianwen",
    booktitle = "Proceedings of the 2024 Joint International Conference on Computational Linguistics, Language Resources and Evaluation (LREC-COLING 2024)",
    month = may,
    year = "2024",
    address = "Torino, Italia",
    publisher = "ELRA and ICCL",
    url = "https://aclanthology.org/2024.lrec-main.828/",
    pages = "9477--9488"
}

@inproceedings{he-etal-2024-decoding,
    title = "Decoding Probing: Revealing Internal Linguistic Structures in Neural Language Models Using Minimal Pairs",
    author = "He, Linyang  and
      Chen, Peili  and
      Nie, Ercong  and
      Li, Yuanning  and
      Brennan, Jonathan R.",
    editor = "Calzolari, Nicoletta  and
      Kan, Min-Yen  and
      Hoste, Veronique  and
      Lenci, Alessandro  and
      Sakti, Sakriani  and
      Xue, Nianwen",
    booktitle = "Proceedings of the 2024 Joint International Conference on Computational Linguistics, Language Resources and Evaluation (LREC-COLING 2024)",
    month = may,
    year = "2024",
    address = "Torino, Italia",
    publisher = "ELRA and ICCL",
    url = "https://aclanthology.org/2024.lrec-main.402/",
    pages = "4488--4497"
}

@inproceedings{ettinger-etal-2023-expert,
    title = "{\textquotedblleft}You Are An Expert Linguistic Annotator{\textquotedblright}: Limits of {LLM}s as Analyzers of {A}bstract {M}eaning {R}epresentation",
    author = "Ettinger, Allyson  and
      Hwang, Jena  and
      Pyatkin, Valentina  and
      Bhagavatula, Chandra  and
      Choi, Yejin",
    editor = "Bouamor, Houda  and
      Pino, Juan  and
      Bali, Kalika",
    booktitle = "Findings of the Association for Computational Linguistics: EMNLP 2023",
    month = dec,
    year = "2023",
    address = "Singapore",
    publisher = "Association for Computational Linguistics",
    url = "https://aclanthology.org/2023.findings-emnlp.553/",
    doi = "10.18653/v1/2023.findings-emnlp.553",
    pages = "8250--8263"
}

@inproceedings{ide2024make,
    title = "How to Make the Most of {LLM}s' Grammatical Knowledge for Acceptability Judgments",
    author = "Ide, Yusuke  and
      Nishida, Yuto  and
      Vasselli, Justin  and
      Oba, Miyu  and
      Sakai, Yusuke  and
      Kamigaito, Hidetaka  and
      Watanabe, Taro",
    editor = "Chiruzzo, Luis  and
      Ritter, Alan  and
      Wang, Lu",
    booktitle = "Proceedings of the 2025 Conference of the Nations of the Americas Chapter of the Association for Computational Linguistics: Human Language Technologies (Volume 1: Long Papers)",
    month = apr,
    year = "2025",
    address = "Albuquerque, New Mexico",
    publisher = "Association for Computational Linguistics",
    url = "https://aclanthology.org/2025.naacl-long.380/",
    doi = "10.18653/v1/2025.naacl-long.380",
    pages = "7416--7432",
    ISBN = "979-8-89176-189-6"
}

@inproceedings{sinha-etal-2023-language,
    title = "Language model acceptability judgements are not always robust to context",
    author = "Sinha, Koustuv  and
      Gauthier, Jon  and
      Mueller, Aaron  and
      Misra, Kanishka  and
      Fuentes, Keren  and
      Levy, Roger  and
      Williams, Adina",
    editor = "Rogers, Anna  and
      Boyd-Graber, Jordan  and
      Okazaki, Naoaki",
    booktitle = "Proceedings of the 61st Annual Meeting of the Association for Computational Linguistics (Volume 1: Long Papers)",
    month = jul,
    year = "2023",
    address = "Toronto, Canada",
    publisher = "Association for Computational Linguistics",
    url = "https://aclanthology.org/2023.acl-long.333/",
    doi = "10.18653/v1/2023.acl-long.333",
    pages = "6043--6063"
}

@article{patil-etal-2024-filtered,
    title = "Filtered Corpus Training ({F}i{CT}) Shows that Language Models Can Generalize from Indirect Evidence",
    author = "Patil, Abhinav  and
      Jumelet, Jaap  and
      Chiu, Yu Ying  and
      Lapastora, Andy  and
      Shen, Peter  and
      Wang, Lexie  and
      Willrich, Clevis  and
      Steinert-Threlkeld, Shane",
    journal = "Transactions of the Association for Computational Linguistics",
    volume = "12",
    year = "2024",
    address = "Cambridge, MA",
    publisher = "MIT Press",
    url = "https://aclanthology.org/2024.tacl-1.87/",
    doi = "10.1162/tacl_a_00720",
    pages = "1597--1615"
}

@inproceedings{oba2024can,
title = "Can Language Models Induce Grammatical Knowledge from Indirect Evidence?",
    author = "Oba, Miyu  and
      Oseki, Yohei  and
      Fukatsu, Akiyo  and
      Haga, Akari  and
      Ouchi, Hiroki  and
      Watanabe, Taro  and
      Sugawara, Saku",
    editor = "Al-Onaizan, Yaser  and
      Bansal, Mohit  and
      Chen, Yun-Nung",
    booktitle = "Proceedings of the 2024 Conference on Empirical Methods in Natural Language Processing",
    month = nov,
    year = "2024",
    address = "Miami, Florida, USA",
    publisher = "Association for Computational Linguistics",
    url = "https://aclanthology.org/2024.emnlp-main.1146/",
    doi = "10.18653/v1/2024.emnlp-main.1146",
    pages = "20591--20603"

}

@inproceedings{mueller2023context,
  title = "In-context Learning Generalizes, But Not Always Robustly: The Case of Syntax",
    author = "Mueller, Aaron  and
      Webson, Albert  and
      Petty, Jackson  and
      Linzen, Tal",
    editor = "Duh, Kevin  and
      Gomez, Helena  and
      Bethard, Steven",
    booktitle = "Proceedings of the 2024 Conference of the North American Chapter of the Association for Computational Linguistics: Human Language Technologies (Volume 1: Long Papers)",
    month = jun,
    year = "2024",
    address = "Mexico City, Mexico",
    publisher = "Association for Computational Linguistics",
    url = "https://aclanthology.org/2024.naacl-long.267/",
    doi = "10.18653/v1/2024.naacl-long.267",
    pages = "4761--4779"

}

@article{linzen-etal-2016-assessing,
    title = "Assessing the Ability of {LSTM}s to Learn Syntax-Sensitive Dependencies",
    author = "Linzen, Tal  and
      Dupoux, Emmanuel  and
      Goldberg, Yoav",
    journal = "Transactions of the Association for Computational Linguistics",
    volume = "4",
    year = "2016",
    address = "Cambridge, MA",
    publisher = "MIT Press",
    url = "https://aclanthology.org/Q16-1037",
    doi = "10.1162/tacl_a_00115",
    pages = "521--535",
}

@article{warstadt2018cola,
    title = "Neural Network Acceptability Judgments",
    author = "Warstadt, Alex  and
      Singh, Amanpreet  and
      Bowman, Samuel R.",
    journal = "Transactions of the Association for Computational Linguistics",
    volume = "7",
    year = "2019",
    address = "Cambridge, MA",
    publisher = "MIT Press",
    url = "https://aclanthology.org/Q19-1040",
    doi = "10.1162/tacl_a_00290",
    pages = "625--641",
}

@book{Levin93,
  address = {Chicago and London},
  author = {Levin, Beth},
  publisher = {University of Chicago Press},
  title = {{English Verb Classes and Alternations: A Preliminary Investigation}},
  year = 1993
}

@inproceedings{gardner-etal-2020-evaluating,
    title = "Evaluating Models{'} Local Decision Boundaries via Contrast Sets",
    author = "Gardner, Matt  and
      Artzi, Yoav  and
      Basmov, Victoria  and
      Berant, Jonathan  and
      Bogin, Ben  and
      Chen, Sihao  and
      Dasigi, Pradeep  and
      Dua, Dheeru  and
      Elazar, Yanai  and
      Gottumukkala, Ananth  and
      Gupta, Nitish  and
      Hajishirzi, Hannaneh  and
      Ilharco, Gabriel  and
      Khashabi, Daniel  and
      Lin, Kevin  and
      Liu, Jiangming  and
      Liu, Nelson F.  and
      Mulcaire, Phoebe  and
      Ning, Qiang  and
      Singh, Sameer  and
      Smith, Noah A.  and
      Subramanian, Sanjay  and
      Tsarfaty, Reut  and
      Wallace, Eric  and
      Zhang, Ally  and
      Zhou, Ben",
    editor = "Cohn, Trevor  and
      He, Yulan  and
      Liu, Yang",
    booktitle = "Findings of the Association for Computational Linguistics: EMNLP 2020",
    month = nov,
    year = "2020",
    address = "Online",
    publisher = "Association for Computational Linguistics",
    url = "https://aclanthology.org/2020.findings-emnlp.117",
    doi = "10.18653/v1/2020.findings-emnlp.117",
    pages = "1307--1323",
}

@article{warstadt-etal-2020-blimp-benchmark,
    title = "{BL}i{MP}: The Benchmark of Linguistic Minimal Pairs for {E}nglish",
    author = "Warstadt, Alex  and
      Parrish, Alicia  and
      Liu, Haokun  and
      Mohananey, Anhad  and
      Peng, Wei  and
      Wang, Sheng-Fu  and
      Bowman, Samuel R.",
    editor = "Johnson, Mark  and
      Roark, Brian  and
      Nenkova, Ani",
    journal = "Transactions of the Association for Computational Linguistics",
    volume = "8",
    year = "2020",
    address = "Cambridge, MA",
    publisher = "MIT Press",
    url = "https://aclanthology.org/2020.tacl-1.25",
    doi = "10.1162/tacl_a_00321",
    pages = "377--392",
}

@inproceedings{samo-etal-2023-blm,
    title = "{BLM}-s/l{E}: A structured dataset of {E}nglish spray-load verb alternations for testing generalization in {LLM}s",
    author = "Samo, Giuseppe  and
      Nastase, Vivi  and
      Jiang, Chunyang  and
      Merlo, Paola",
    editor = "Bouamor, Houda  and
      Pino, Juan  and
      Bali, Kalika",
    booktitle = "Findings of the Association for Computational Linguistics: EMNLP 2023",
    month = dec,
    year = "2023",
    address = "Singapore",
    publisher = "Association for Computational Linguistics",
    url = "https://aclanthology.org/2023.findings-emnlp.821",
    doi = "10.18653/v1/2023.findings-emnlp.821",
    pages = "12276--12287",
}

@inproceedings{sakaguchi2020winogrande,
  title={{W}ino{G}rande: An Adversarial {W}inograd Schema Challenge at Scale},
  author={Sakaguchi, Keisuke and Le Bras, Ronan and Bhagavatula, Chandra and Choi, Yejin},
  booktitle={Proceedings of the AAAI Conference on Artificial Intelligence},
  volume={34},
  number={05},
  pages={8732--8740},
  year={2020},
  doi={10.1609/aaai.v34i05.6399}
}

@inproceedings{mccoy-etal-2019-right,
    title = "Right for the Wrong Reasons: Diagnosing Syntactic Heuristics in Natural Language Inference",
    author = "McCoy, R. Thomas  and
      Pavlick, Ellie  and
      Linzen, Tal",
    editor = "Korhonen, Anna  and
      Traum, David  and
      M{\`a}rquez, Llu{\'i}s",
    booktitle = "Proceedings of the 57th Annual Meeting of the Association for Computational Linguistics",
    month = jul,
    year = "2019",
    address = "Florence, Italy",
    publisher = "Association for Computational Linguistics",
    url = "https://aclanthology.org/P19-1334/",
    doi = "10.18653/v1/P19-1334",
    pages = "3428--3448"
}

@misc{chollet2019measure,
      title={On the Measure of Intelligence}, 
      author={François Chollet},
      year={2019},
      eprint={1911.01547},
      archivePrefix={arXiv},
      primaryClass={cs.AI},
  journal={arXiv preprint arXiv:1911.01547v2},
      url={https://arxiv.org/abs/1911.01547}, 
}
\bibliographystyle{acl_natbib}

\clearpage
\appendix

\pagebreak\pagebreak\pagebreak

\section*{Reproducibility}

\section{Data Sampling, Generation Protocol and Generation Constraints}

\label{sec:app:data}

\paragraph{Sampling Strategy}
\label{sec:app:sampling}
We draw from BLiMP’s 67 phenomena (UIDs), each with $\sim$1{,}000 minimal pairs. For every UID we sample $n{=}100$ pairs uniformly without replacement (population $N{=}1{,}000$), using a fixed seed (\texttt{42}) and a UID–salted hash to break ties. Sampling rate is 10\% per UID.
Each UID yields 100 prompt files and 100 instantiated tasks.

\paragraph{Data–Generation Model and Settings}\label{app:eval:datagen}
We use \texttt{claude-sonnet-4.6} with Anthropic API to generate the data. Table~\ref{tab:datagen-model} shows the decoding settings.
\begin{table}[h]
\centering
\footnotesize
\begin{tabular}{p{2cm}lp{3.5cm}}
\toprule
\textbf{Field} & \textbf{Value} & \textbf{Notes} \\
\midrule
Temperature & 0.1 & Near-deterministic for stability \\
Max tokens (stages 1–3) & 4096 & Feature extraction, RPM pattern mapping, abstract template generation\\
Max tokens (stage 4) & 8192 & Instantiation \\
Retries & 3 & Three pass per item \\
\bottomrule
\end{tabular}
\caption{Model and decoding settings for data creation.}
\label{tab:datagen-model}
\end{table}

\paragraph{Task Instantiation Constraints}
The data instantiation follows six constraints. (i)~All context sentences must be grammatical. (ii)~They must not contain notation or meta-commentary. (iii)~The final sentence of the last paradigm must be the canonical full-instance form constructed from the seed's lexical material. (iv)~All sentences must be distinct. (v)~The context must be thematically coherent. (vi)~The surface form must realise the abstract relations specified in the template.

\section{Data Validation Details}
\label{app:validation}

\subsection{Automatic Validation}
\label{app:val-pipeline}

A deterministic checker validates every instance before it enters the release pool. 

\paragraph{Structural checks (abandon on failure).}
An instance is abandoned (i) if the context does not contain exactly eight pairwise-distinct sentences; (ii) if context line 8 does not match the acceptable seed sentence verbatim after white space normalisation; (iii) if the answer set does not contain the required candidate labels and cardinalities; (iv) if any candidate sentence is the same as a context sentence or another candidate, or if any required YAML field is missing or unparseable.

\paragraph{Content checks (warning only).}
Three checks produce warnings that are recorded but do not lead to rejection; (i) a surface-violation candidate that differs from the acceptable seed by only a single function word;
(ii) a phenomenon-violation candidate whose token count exceeds the seed's by more than four; (iii) reasoning commentary detected in output fields through word-boundary pattern matching.

\paragraph{Results}
The median per-phenomenon acceptance rate is 99\% and 56 of 67
phenomena exceed 90\%. The dominant failure type is 
collisions between the distractor and the context, where a candidate answer is the same as 
a context sentence.

\noindent
\begin{footnotesize}
\begin{tabular}{lrr}
     \\
\toprule
\textbf{Stage} & \textbf{Valid} & \textbf{Abandoned} \\
\midrule
Sonnet (6700 candidates) & 5530  & 1170 \\
\quad distractor = context & & 785 \\
\quad context duplicates & & 198 \\
\quad other & & 187 \\
\addlinespace
Opus repair (1170 attempts) & 839 & 331 \\
\midrule
\textbf{Combined} & \textbf{6369 } & \textbf{331 } \\
Percent & 95.1 & 4.9\\
\bottomrule
\end{tabular}
\end{footnotesize}
\begin{table*}[]
\centering\footnotesize
\begin{tabular}{llrrrrcr}
\toprule
\textbf{Q} & \textbf{Dimension} & \textbf{$n$} & \textbf{A\%} & \textbf{B\%} & \textbf{Agr\%} & \textbf{$\kappa$} & \textbf{AC$_1$} \\
\midrule
\addlinespace
  Q1 & Context grammaticality & 134 & 88.8\% & 87.3\% & 88.1\% & 0.433 & 0.849 \\
  Q2 & Correct is uniquely best & 134 & 84.3\% & 74.6\% & 81.3\% & 0.436 & 0.723 \\
  Q3 & ORIGINAL\_BAD ungrammatical & 134 & 97.8\% & 92.5\% & 91.8\% & 0.124 & 0.910 \\
  Q4 & L1 ungrammatical & 134 & 77.6\% & 80.6\% & 86.6\% & 0.594 & 0.799 \\
  Q5 & L2 ungrammatical & 134 & 73.1\% & 82.1\% & 79.1\% & 0.406 & 0.680 \\
  Q6 & S1 grammatical in isolation & 134 & 91.0\% & 90.3\% & 85.8\% & 0.162 & 0.829 \\
  Q7 & S2 grammatical in isolation & 134 & 96.3\% & 95.5\% & 93.3\% & 0.147 & 0.927 \\
  Q8 & F1 surface ill-formed & 134 & 99.3\% & 93.3\% & 92.5\% & -0.014 & 0.920 \\
  Q9 & F2 surface ill-formed & 134 & 98.5\% & 88.1\% & 86.6\% & -0.027 & 0.846 \\
\midrule
  & Pooled Q1--Q9 & 1206 & & & & 0.379 & \textbf{0.839} \\
  & \quad 95\% CI on $\kappa$ & & & & & [0.299, 0.457] & \\
\midrule
  Q10 & Naturalness (1-5) & 134 & 4.00 & 3.14 & & \textbf{0.240} & \\
  Q11 & Pattern visibility (1-5) & 134 & 3.56 & 4.16 & & \textbf{0.285} & \\
\bottomrule
\end{tabular}
\caption{Per-question annotator agreement in Round~1. For the binary questions, we report each annotator's acceptance rate (A and B), percent agreement (Agr), Cohen's $\kappa$, and Gwet's AC$_1$. Scale questions are rated 1--5, with each annotator's mean rating and weighted $\kappa$.}
\label{tab:perq-round-1}
\end{table*}

\subsection{Human Validation}
\label{app:val-protocol}

Two annotators evaluate a stratified sample across two rounds: one author who did not participate in template design or data generation, and one external researcher. Each round begins with a joint calibration phase. All reported numbers come from independently annotated instances.
Each instance is evaluated on ten binary checks and two five-point scales, as indicated in detail in the main paper.

\paragraph{Round~1}
The first round samples two instances per phenomenon (134 instances, 67 phenomena). 
The core composite (Q1$\wedge$Q2$\wedge$Q3, both annotators validate) reaches 80 of 134 instances (59.7\%). The full composite (Q1--Q9, both validate) reaches 41 (30.6\%). Pooled agreement across Q1--Q9 is AC$_1 = .84$ ($\kappa = .38$). Mean naturalness is 3.6 and mean pattern visibility is 3.9. 

\paragraph{Full failure taxonomy} 
The 19 phenomena that were not validated (core=zero) 
have an identifiable cause at the template, seed, or generation level. They comprise  island phenomena, whose templates identified an ungrammatical extraction as the correct answer; ellipsis phenomena generated under an earlier version that modified seed sentences; six phenomena with cross-paradigm structural inconsistencies; five phenomena with mistakes of different forms in  the distractors;
one error in the generation of the context set;
one phenomenon whose source violation was deemed too subtle to be identifiable; one phenomenon with excessively complex NPs.

\paragraph{Template redesign}
Two sources of evidence guided template fixes: the human validation diagnosis and the automatic validation logs. 
From human validation, 15 templates are redesigned to address the failure categories that the annotators identified (island inversion, cross-paradigm inconsistency, distractor competition, context quality). 
From automatic validation, a systematic comparison of all 67 phenomena against the source data reveals 12 additional misalignments: eight phenomena where the template assumed a fixed number or polarity form that not all seeds share, and four where the template tested a related but structurally distinct construction from what the source data provides. 
Two further phenomena receive more compact designs to reduce output length and prevent truncation. 
In total, 29 of 67 templates are revised. 
After redesign, all affected instances are regenerated with the same prompt and seeds. The automatic validator is applied identically.

\paragraph{Round~2}
The second round validates the 21 phenomena that Round 1 identified as problematic.
We sample two instances per phenomenon (42 instances).
The remaining 46 phenomena retain their Round 1 validation.\footnote{
The Round 2 protocol refines the annotation criteria in three ways.
First, Q3--Q5 ask whether the candidate ``violates the stated linguistic constraint'' rather than whether it is ``ungrammatical.''
The constraint and its subconstraints appear on each slide. This captures semantic and selectional violations that are not syntactically ill-formed. Second, Q6--Q7 require a double condition: the candidate must be acceptable English and must not fit the context pattern. Third, annotators see the intended role of each candidate (CORRECT, SEED\_BAD, L1, L2, S1, S2, F1, F2) because the task is label validation, not blind acceptability judgment. 
}
After independent annotation, the annotators meet to discuss disagreements.
The post-discussion consensus judgments are the reported Round 2 results.

The core composite is validated by both annotators for  38 of 42 instances (90.5\%), the full composite for 35 (83.3\%). The general check (Q0) passes for 40 of 42 (95.2\%). Q3 (seed-pair validity) and Q8 (morphological distractor) both reach 100\%. Pooled agreement is AC$_1 = .98$ ($\kappa = .63$). Mean naturalness is 3.4 and mean pattern visibility is 3.9. 

The four phenomena where core is validated on only one of two instances are 
\textit{ellipsis\_n\_bar\_2} (source sentence with marginal grammar), \textit{inchoative} (verb at the boundary of inchoative use), \textit{wh\_island} (annotator preference for a different wh-word), and \textit{wh\_questions\_subject\_gap\_long\_distance} (nested relative clauses at the acceptability boundary).

\paragraph{Observations about the source data}
A small number of failures trace back to properties of the source sentences rather than to the generation pipeline. Three patterns recur: seed sentences at the boundary of acceptability for the tested construction, structurally complex seed NPs that strain processing in an eight-sentence context, and punctuation conventions in the source data that differ from standard orthography. They constrain the achievable quality ceiling for the affected phenomena but do not affect the pipeline's structural validity.

\begin{table*}[]
\centering\footnotesize
\begin{tabular}{llrrrrcr}
\toprule
\textbf{Q} & \textbf{Dimension} & \textbf{$n$} & \textbf{A\%} & \textbf{B\%} & \textbf{Agr\%} & \textbf{$\kappa$} & \textbf{AC$_1$} \\
\midrule
  Q0 & Context provides structural scaffold & 42 & 95.2\% & 100.0\% & 95.2\% & 0.000 & 0.950 \\
\addlinespace
  Q1 & Context acceptability & 42 & 95.2\% & 92.9\% & 97.6\% & 0.788 & 0.973 \\
  Q2 & Correct is uniquely best & 42 & 92.9\% & 95.2\% & 97.6\% & 0.788 & 0.973 \\
  Q3 & SEED\_BAD is target-invalid & 42 & 100.0\% & 100.0\% & 100.0\% & 1.000 & 1.000 \\
  Q4 & L1 is target-invalid & 42 & 100.0\% & 92.9\% & 92.9\% & 0.000 & 0.923 \\
  Q5 & L2 is target-invalid & 42 & 95.2\% & 92.9\% & 97.6\% & 0.788 & 0.973 \\
  Q6 & S1 acceptable + doesn't fit pattern & 42 & 97.6\% & 97.6\% & 100.0\% & 1.000 & 1.000 \\
  Q7 & S2 acceptable + doesn't fit pattern & 42 & 97.6\% & 97.6\% & 100.0\% & 1.000 & 1.000 \\
  Q8 & F1 has surface error & 42 & 100.0\% & 100.0\% & 100.0\% & 1.000 & 1.000 \\
  Q9 & F2 has surface error & 42 & 100.0\% & 92.9\% & 92.9\% & 0.000 & 0.923 \\
\midrule
  & Pooled Q1--Q9 & 378 & & & & 0.629 & 0.975 \\
  & \quad 95\% CI on $\kappa$ & & & & & [0.355, 0.821] & \\
\midrule
  Q10 & Naturalness (1-5) & 42 & 4.14 & 2.60 & & 0.112 & \\
  Q11 & Pattern visibility (1-5) & 42 & 3.71 & 4.12 & & 0.222 & \\
\bottomrule
\end{tabular}
\caption{Per-question annotator agreement in Round~2. For the binary questions, we report each annotator's acceptance rate (A and B), percent agreement (Agr), Cohen's $\kappa$, and Gwet's AC$_1$. Scale questions are rated 1--5, with each annotator's mean rating and weighted $\kappa$.}
\label{tab:perq-round-2}
\end{table*}

\paragraph{Agreement Metrics}
\label{app:val-agreement}

We report Gwet's AC$_1$ as the primary metric for binary questions, with Cohen's $\kappa$ and PABAK in the tables. AC$_1$ is  appropriate because several questions have acceptance rates above 90\%, where  $\kappa$ is not robust. The pooled AC$_1$ across Q1--Q9 is 0.84 in Round 1 and 0.98 in Round 2.
For the five-point scale questions, we report linearly weighted $\kappa$. The two annotators show a consistent offset on naturalness (Round 1: A\,=\,4.0, B\,=\,3.1; Round 2: A\,=\,4.1, B\,=\,2.6) but agree more closely on pattern visibility (Round 1: A\,=\,3.6, B\,=\,4.2;
Round 2: A\,=\,3.7, B\,=\,4.1). The offset reflects different calibration of the naturalness scale; it is stable across rounds.

\section{Experimental Settings}\label{app:repro}

\begin{table}[ht!]
\centering
\footnotesize
\setlength{\tabcolsep}{4pt}
\begin{tabular}{@{}llll@{}}
\toprule
\multicolumn{2}{@{}l}{\textit{Generation}} & \multicolumn{2}{l}{\textit{Analysis}}\\
Runs per item & 3 & $N_{\text{boot}}$ & 2000 \\
Temperature & 0.0 & $N_{\text{perm}}$ & 10000 \\
Top-$p$ & 1.0 & Conf. level & 95\% \\
Max out tokens & 512 & MC correction & Holm \\
Items/phenom. & $\le$50 & Entropy $\alpha$ & $10^{-3}$ \\
 & & Seed & 42 \\
\midrule
\multicolumn{2}{@{}l}{\textit{Chance baselines}} & \multicolumn{2}{l}{} \\
MP pairwise & 0.5 & MP logprob & 0.5 \\
MP accept. & 0.25 & Paradigm (8-way) & 0.125 \\
\bottomrule
\end{tabular}
\caption{Experimental and analysis settings.
\textsc{Models (prompted, all conditions):} Llama-3.1-8B/70B-Instruct (Meta), Mistral-Nemo-Instruct-2407, Mistral-Small-24B-Instruct-2501 (Mistral), DeepSeek-V3-0324 (DeepSeek), GPT-4.1-mini (OpenAI).
\textsc{Likelihood scoring} (the two Llama + two Mistral models): per-token normalised log-likelihood.
Chance baselines apply only to cross-format accuracy comparisons, where answer spaces differ.}
\label{tab:repro}
\end{table}

Table~\ref{tab:repro} lists the generation, model, and analysis settings.
All runs use English data over 67 BLiMP phenomena, three runs per item, greedy decoding.

\section{Prompts and Response Handling}\label{app:prompts}

\begin{figure*}[ht!]
\centering
\footnotesize
\renewcommand{\arraystretch}{1.1}
\begin{tabular}{@{}p{0.48\textwidth}p{0.48\textwidth}@{}}
\toprule
\textbf{Paradigm, multiple choice} & \textbf{Paradigm, generate-and-select} \\
\midrule
\begin{lstlisting}[style=prompt]
Read the CONTEXT and the OPTIONS.
Choose the single best next sentence
that follows the same pattern.
Copy it EXACTLY from the OPTIONS.
Output exactly two lines:
SELECTED: <exact sentence>
ANSWER: <LETTER>
 
CONTEXT:
1. <s1>  ...  7. ?
OPTIONS:
A. <opt A>  ...  H. <opt H>
SELECTED:
\end{lstlisting}
&
\begin{lstlisting}[style=prompt]
Step 1: From the CONTEXT only,
generate the next sentence.
Step 2: Compare with the OPTIONS and
choose the single best match.
Copy it EXACTLY from the OPTIONS.
Output exactly three lines:
GENERATED: <your sentence>
SELECTED: <exact sentence>
ANSWER: <LETTER>
 
CONTEXT: ...  OPTIONS: ...
GENERATED:
\end{lstlisting}
\\
\midrule
\textbf{Minimal pair, pairwise} & \textbf{Minimal pair, acceptability} \\
\midrule
\begin{lstlisting}[style=prompt]
Choose the more acceptable sentence.
Copy it EXACTLY from the OPTIONS.
Output exactly two lines:
SELECTED: <exact sentence>
ANSWER: <A or B>
 
OPTIONS:
A. <sentence a>
B. <sentence b>
SELECTED:
\end{lstlisting}
&
\begin{lstlisting}[style=prompt]
Judge whether the following sentence
is acceptable in the target language.
Output exactly one line:
JUDGMENT: ACCEPTABLE or UNACCEPTABLE
 
SENTENCE:
<sentence>
JUDGMENT:
\end{lstlisting}
\\
\midrule
\multicolumn{2}{@{}p{0.97\textwidth}@{}}{\textbf{Paradigm, answer-only control.} The context is removed and the option set is presented alone; the instruction asks the model to choose the best sentence from the OPTIONS only. The generate-and-select variant replaces Step~1 with an instruction to infer the target from the options alone.}\\
\midrule
\multicolumn{2}{@{}p{0.97\textwidth}@{}}{\textbf{Likelihood scoring} uses no instruction prompt. For the paradigm task each candidate is appended to the context and scored by per-token normalised log-likelihood, and the highest-scoring candidate is selected. For the minimal pair the two sentences are scored in isolation, and the model is counted correct when it assigns higher normalised log-likelihood to the acceptable sentence.}\\
\bottomrule
\end{tabular}
\caption{The evaluation prompts.  The two bottom panels describe how the answer-only control and likelihood scoring are derived.}
\label{fig:prompts}
\end{figure*}

\begin{algorithm}[]
\footnotesize
\begin{algorithmic}[1]
\Require response text, the eight options for this instance
\Ensure a predicted candidate, or \textsc{non-compliant}
\State $s \gets$ sentence after \texttt{SELECTED:}
\If{$s$ matches an option}
  \State \Return that option \Comment{selected sentence: strongest}
\EndIf
\If{the \texttt{SELECTED:} line carries a letter}
  \State \Return that letter \Comment{selected letter}
\EndIf
\If{an \texttt{ANSWER:} letter is present}
  \State \Return that letter \Comment{explicit answer}
\EndIf
\State $g \gets$ sentence after \texttt{GENERATED:}
\If{$g$ matches an option}
  \State \Return that option \Comment{generated sentence: weakest}
\EndIf
\State \Return \textsc{non-compliant}
\end{algorithmic}
  \caption{\small Response-to-candidate decision. Levels are tried in order; the first that resolves is the prediction. Sentence matching is whitespace and case normalised with terminal punctuation stripped, with exact match first, then the best option above a similarity threshold.}
\label{alg:parsing}
\end{algorithm}

\begin{figure}[ht!]
\centering\footnotesize
\resizebox{\columnwidth}{!}{%
\begin{tabular}{lll}
\toprule
Field      & Trusted anchor                    & Fallback                                      \\ \midrule
Selection  & \texttt{SELECTED:}~\textit{sent}  & letter on the line (\texttt{A.}, \texttt{B)}) \\
Answer letter & \texttt{ANSWER:}~\textsc{x} & \begin{tabular}[c]{@{}l@{}}\texttt{FINAL/CHOICE/OPTION:}\\ \textsc{x}\end{tabular} \\
Generation & \texttt{GENERATED:}~\textit{sent} & ---                                           \\
Judgment   & \texttt{JUDGMENT:}~\textsc{label} & bare \textsc{accept.}/\textsc{unaccept.}      \\ \bottomrule
\end{tabular}%
}
\caption{Anchors used to read a response. Trusted anchors are matched first; a bare letter or option-prefixed line is accepted only when exactly one such line is present, to avoid matching an echoed option list. \textsc{x} is a letter A--H.}
\label{tab:anchors}
\end{figure}

Figure~\ref{fig:prompts} shows the evaluation prompts and  the decoding details for the experiments, discussed in section \ref{sec:method}. 
For the minimal-pair acceptability task the response is read with the judgment anchor (Figure~\ref{tab:anchors}) and compared to the gold label.
A missing or ambiguous judgment is non-compliant.
Compliance is the proportion of scored responses and is reported separately from accuracy, since the capacity to follow the output format is orthogonal to linguistic competence.
Decoding is deterministic (temperature $0$, top-$p$ $1.0$) with a fixed token ceiling per task, and few-shot exemplars are drawn from a held-out pool per phenomenon, fixed by seed, with order randomised once and reused across runs.

\paragraph{Response parsing}
We map each response to one of the eight candidates by a fixed priority cascade (Algorithm~\ref{alg:parsing}) that reads ordered anchors (Figure~\ref{tab:anchors}) and accepts the first valid match.
Selection evidence outranks an explicit answer letter, which outranks a generated-sentence match.
A response that reaches the end of the cascade without a match is non-compliant and excluded from accuracy.

\section{Metrics and Definitions}\label{app:metrics}

\paragraph{Discrimination}\label{app:metrics:discrimination}
For a phenomenon $p$ evaluated by models $M=\{m_1,\dots,m_k\}$, discrimination is the variance of accuracy across models,
\begin{equation}
D(p)=\mathrm{Var}\big(\{A(m_i,p)\mid m_i\in M\}\big),
\end{equation}
where $A(m_i,p)$ is the accuracy of model $m_i$ on $p$.
Discrimination depends on the model set $M$; we hold $M$ fixed within each comparison and report only matched-model-set contrasts inferentially.

\paragraph{Matched discrimination contrast}\label{app:metrics:matched}
To compare two evaluation formats on the same footing, we compute discrimination for each format on the same phenomena and the same models, and take the paired per-phenomenon difference,
\begin{equation}
\Delta D(p) = D_{\text{paradigm}}(p) - D_{\text{baseline}}(p).
\end{equation}
We test $\Delta D$ with a sign-flip permutation test over phenomena ($N_{\text{perm}}$ resamples) and report the mean, a bootstrap $95\%$ confidence interval, and the matched-pairs effect size $r$.
For cross-format accuracy comparisons, where the answer spaces differ, we also report a chance-corrected discrimination computed on accuracies rescaled by the per-format chance baseline (Figure~\ref{tab:repro}).

\paragraph{Task compliance}\label{app:metrics:compliance}
For model $m$ in condition $c$,
\begin{equation}
\mathrm{Compliance}(m,c)=\frac{|\text{valid responses}|}{|\text{total responses}|}.
\end{equation}
A response is valid when it parses to one of the eight candidates (paradigm), matches an option (minimal-pair pairwise), or yields a parsed acceptability label (acceptability).
Non-compliant responses include missing or multiple selections, truncated output, and unparseable format.

\paragraph{Diagnostic gain}\label{app:metrics:gain}
For model $m$ and phenomenon $p$, the error rate on scored responses is $e(m,p)=1-A(m,p)$.
Let $(n_{\text{phen}},n_{\text{pat}},n_{\text{surf}})$ be the counts of phenomenon, pattern, and surface violations over scored responses, and define smoothed proportions
\[
\tilde q_k=\frac{n_k+\alpha}{(n_{\text{phen}}+n_{\text{pat}}+n_{\text{surf}})+3\alpha},
\quad \alpha=10^{-3},
\]
for $k\in\{\text{phen},\text{pat},\text{surf}\}$.
The normalised entropy of the violation distribution over three types is
\begin{equation}
H(m,p)=\frac{-\sum_{k}\tilde q_k\log \tilde q_k}{\log 3},
\end{equation}
which is $1$ when the three types are equally frequent and $0$ when all errors fall in one type.
The diagnostic gain is the product of the error rate and this entropy,
\begin{equation}
G(m,p)=e(m,p)\cdot H(m,p).
\label{eq:gain}
\end{equation}
If $n_{\text{phen}}+n_{\text{pat}}+n_{\text{surf}}=0$, we set $H(m,p)=0$ and hence $G(m,p)=0$.
We report the phenomenon-level mean $\overline{G}(p)=\frac{1}{|M|}\sum_{m\in M}G(m,p)$.
The original unacceptable seed sentence is grouped with phenomenon violations, since it breaks the target constraint.

\paragraph{Few-shot gain}\label{app:metrics:fewshot}
For $k\in\{1,5\}$ shots and setting $s$,
\begin{equation}
\Delta_k(m,p,s)=A_k(m,p,s)-A_0(m,p,s).
\end{equation}

\paragraph{Uncertainty and correction}\label{app:metrics:uncertainty}
We report $95\%$ bootstrap confidence intervals by resampling within each cell ($N_{\text{boot}}$ resamples, fixed seed).
For differences, we bootstrap the contrast and report percentile intervals.
Across the families of contrasts we control the family-wise error rate with the Holm correction.

\pagebreak\pagebreak

\section{Complementary  results}\label{app:full_results}

\begin{table}[ht!]
\centering\footnotesize
\begin{tabular}{@{}lccc@{}}
\toprule
Task & $n$ & Pearson $r$ & $p$ \\
\midrule
Multiple choice      & 242 & 0.75 & $<10^{-44}$ \\
Generate-and-select & 237 & 0.65 & $<10^{-29}$ \\
Minimal pair         & 242 & 0.78 & $<10^{-49}$ \\
\bottomrule
\end{tabular}
\caption{Stability of five-shot accuracy. Each row correlates per-(model, phenomenon) accuracy under two exemplar subsets for one task type.}
\label{tab:stability}
\end{table}

\paragraph{Stability}\label{app:stability}
Table~\ref{tab:stability} reports the correlation between the main few-shot pack and a second exemplar pack, per task type.

\begin{table*}[ht!]
\centering\footnotesize
\begin{tabular}{lrrrrrrl}
\toprule
\multicolumn{8}{l}{\textbf{(a) Discrimination $D$: paradigm (BLM) vs minimal pair (BLiMP), matched scoring}}\\
\midrule
Comparison & models & $D_{\mathrm{BLM}}$ & $D_{\mathrm{MP}}$ & $\Delta D$ & above & perm.\ $p$ & sig. \\
\midrule
pairwise (prompted) & 6 & 0.0096 & 0.0101 & -0.0006 & 42/67 & 0.61 & no \\
acceptability (prompted) & 6 & 0.0096 & 0.0131 & -0.0035 & 29/67 & 0.97 & no \\
likelihood (matched) & 4 & 0.0260 & 0.0031 & +0.0230 & 59/67 & 0.0001 & yes \\
\midrule
\multicolumn{8}{l}{\textbf{(b) Protocol contrasts (paradigm accuracy, percentage points)}}\\
\midrule
Contrast & $n$ & $\Delta$ & 95\% CI & $p_{\mathrm{Holm}}$ & $r$ & sig. \\
\midrule
prompted $-$ likelihood (paradigm) & 67 & +14.5 & [10.3, 18.8] & 2.5e-07 & 0.67 & yes \\
MCQ $-$ generate-select & 67 & +3.0 & [1.9, 4.2] & 1.2e-05 & 0.56 & yes \\
\bottomrule
\end{tabular}
\caption{Scoring-method comparisons. Panel~(a) reports discrimination $D$ for the paradigm task and the minimal pair under matched scoring, with the difference $\Delta D$, the number of phenomena above the diagonal, the permutation-test $p$ value, and Holm significance. Panel~(b) reports paradigm-accuracy contrasts in percentage points, with $95\%$ confidence intervals, Holm-corrected $p$ values, effect size $r$, and significance. Discrimination $p$ values are from the permutation test; protocol contrasts are from Wilcoxon signed-rank tests on phenomenon means with Holm correction.}
\label{tab:scoring-methods}
\end{table*}

\paragraph{Scoring-method comparisons}
Table~\ref{tab:scoring-methods} compares likelihood scoring and prompted scoring methods for minimal pair (BLiMP) baselines, and for paradigm (BLM) tasks.

\begin{table}[ht!]
\centering\footnotesize
\setlength{\tabcolsep}{2pt}

\begin{tabular}{@{}lrcc@{}}
\toprule
Category & $n$ & $\bar{G}$ & $D$ \\
 & & \footnotesize[95\% CI] & \footnotesize[95\% CI] \\
\midrule
Island constraints  & 8  & .117 {\scriptsize[.060,.188]} & .0095 {\scriptsize[.0058,.0140]} \\
Filler–gap          & 7  & .115 {\scriptsize[.054,.214]} & .0108 {\scriptsize[.0069,.0168]} \\
Quantification      & 4  & .079 {\scriptsize[.032,.145]} & .0133 {\scriptsize[.0041,.0225]} \\
Argument structure  & 14 & .067 {\scriptsize[.049,.084]} & .0105 {\scriptsize[.0072,.0143]} \\
Ellipsis            & 2  & .066 {\scriptsize[.043,.089]} & .0082 {\scriptsize[.0061,.0103]} \\
Polarity (NPI)      & 7  & .062 {\scriptsize[.039,.084]} & .0101 {\scriptsize[.0048,.0159]} \\
Binding             & 7  & .062 {\scriptsize[.037,.090]} & .0059 {\scriptsize[.0024,.0102]} \\
Agreement           & 16 & .048 {\scriptsize[.038,.059]} & .0098 {\scriptsize[.0046,.0187]} \\
Morphology          & 2  & .017 {\scriptsize[.003,.031]} & .0016 {\scriptsize[.0013,.0020]} \\
\bottomrule
\end{tabular}
\caption{Diagnostic gain $\overline{G}$ and discrimination ($D$) for all linguistic categories, with bootstrap $95\%$ confidence intervals and the number of phenomena per category. Six models, paradigm multiple choice, zero-shot.}
\label{tab:gd_category_full}
\end{table}

\paragraph{Diagnostic gain by category, full}\label{app:gd_full}
Table~\ref{tab:gd_category_full} gives diagnostic gain and discrimination for every linguistic category, providing the full version of the results shown in Figure \ref{fig:rq2_gain_cat}, in the main text.

\paragraph{Top-twelve results} Table~\ref{tab:perphen_full} reports accuracy and discrimination for each of the top-twelve phenomena, under the main conditions, ordered by diagnostic gain.

\begin{table}[ht!]
\centering\footnotesize
\setlength{\tabcolsep}{4pt}

\setlength{\tabcolsep}{2pt}
\begin{tabular}{lccrr}
\toprule
Phenomenon & Acc$_{\mathrm{BLM}}$ & Acc$_{\mathrm{BLiMP}}$ & $D$ & $\bar{G}$ \\
\midrule
wh-vs-that, +gap, long-dist. & 36.0 & 55.3 & .0067 & .396 \\
sentential subject island    & 54.1 & 53.9 & .0028 & .329 \\
wh island                    & 74.9 & 66.8 & .0060 & .177 \\
exist.\ there quant.\ 2      & 71.9 & 50.8 & .0272 & .164 \\
complex NP island            & 79.8 & 39.1 & .0057 & .140 \\
transitive                   & 79.0 & 89.0 & .0144 & .135 \\
princ.\ A domain 2           & 80.8 & 86.2 & .0075 & .128 \\
wh-vs-that, +gap             & 76.7 & 53.3 & .0282 & .119 \\
npi present 1                & 87.7 & 82.7 & .0185 & .105 \\
irreg.\ plural S-V agr.\ 1   & 84.2 & 97.6 & .0009 & .102 \\
inchoative                   & 86.2 & 74.9 & .0091 & .101 \\
passive 2                    & 70.2 & 90.9 & .0213 & .097 \\
\bottomrule
\end{tabular}
\caption{The twelve phenomena with the highest diagnostic gain. Acc$_{\mathrm{BLM}}$ and Acc$_{\mathrm{BLiMP}}$ are mean accuracy across the six models for the paradigm task (MCQ, zero-shot) and the binary pairwise baseline; $D$ is cross-model discrimination on the paradigm task; $\bar{G}$ is diagnostic gain.}
\label{tab:perphen_full}
\end{table}
\begin{figure}[ht!]
    \centering
    \includegraphics[width=\linewidth]{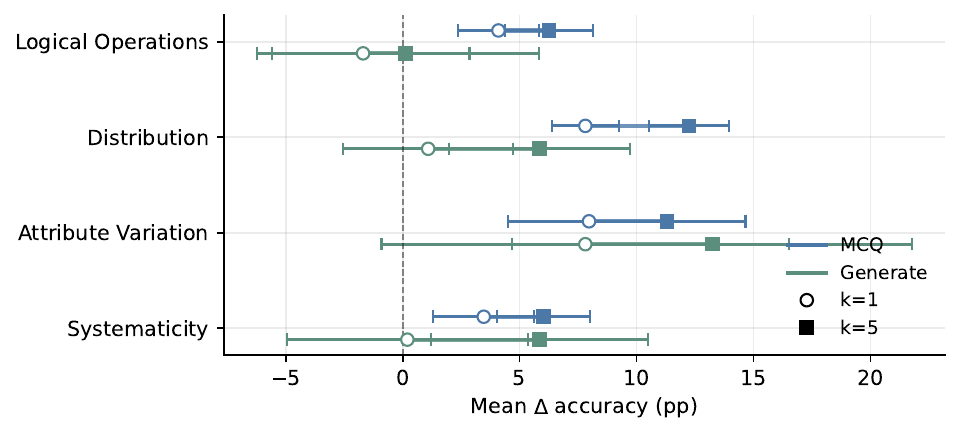}
    \caption{Few-shot accuracy gain by RPM pattern categories, for one-shot and five-shot relative to zero-shot, multiple- and generate-and-select settings.
    }
    \label{fig:fewshot_by_rpm}
\end{figure}
 
\begin{figure}[ht!]
    \centering
    \includegraphics[width=0.9\linewidth]{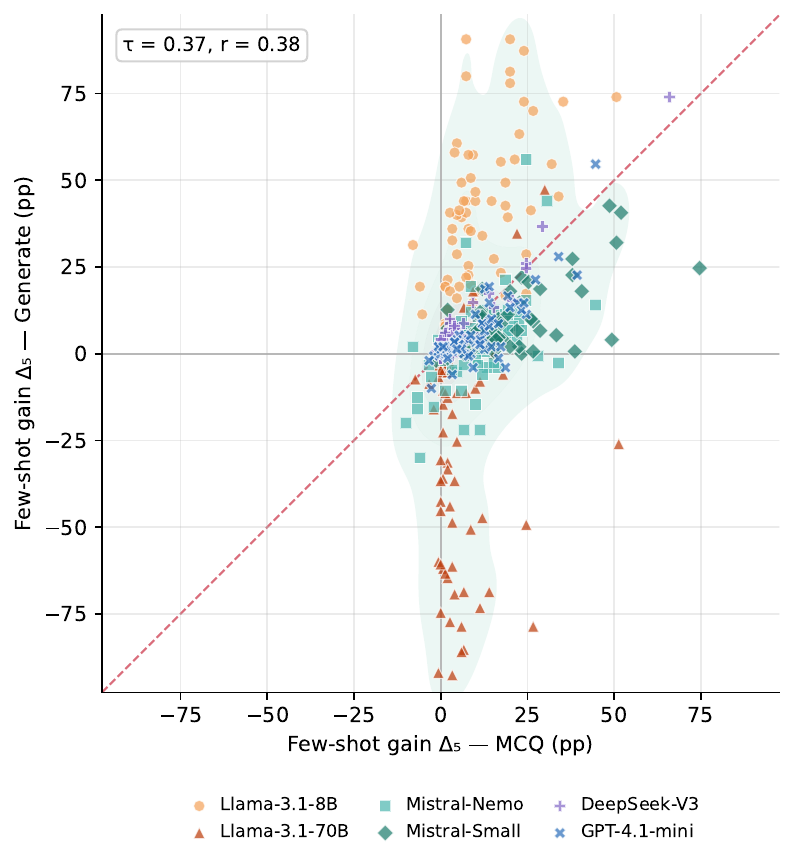}
    \caption{Per-phenomenon five-shot gain against zero-shot accuracy, multiple-choice setting. Each point is a phenomenon.
    }
    \label{fig:fewshot_scatter}
\end{figure}

\paragraph{Few-shot and ablation detail}\label{app:fewshot_full}
Figure~\ref{fig:fewshot_by_rpm} breaks down  the few-shot gain by linguistic category, and Figure~\ref{fig:fewshot_scatter} shows the per-phenomenon gain.

\paragraph{Phenomenon Mapping Table}
\label{app:uid-rpm}

The mapping from linguistic phenomenon to RPM category is shown in Table \ref{tab:uid_rpm_mapping}.
This categorisation determines the shape of the BLM.

\begin{figure*}[b!]
\centering
\tiny
\setlength{\tabcolsep}{2pt}
\begin{tabular}{@{}llllc@{}}
\toprule
\multicolumn{1}{c}{\textbf{Linguistics Term}}&
\multicolumn{1}{c}{  \textbf{Phenomenon (UID)} }&
  \textbf{RPM Primary Category} &
  \multicolumn{1}{c}{\textbf{Secondary Categories}} &
  \textbf{Secondary Deltas} \\ \midrule
\multicolumn{5}{c}{\textbf{Morphology (n=18)}} \\ \midrule
\rowcolor[HTML]{FFFFFF} 
\cellcolor[HTML]{FFFFFF}{ } &
  { anaphor\_gender\_agreement} &
  \cellcolor[HTML]{A4B9DB}{\color[HTML]{4B3C74} Logical Operations} &
  { Distribution;Systematicity;Attribute Variation} &
  {\color[HTML]{1D2715} 1;1;2} \\
\rowcolor[HTML]{FFFFFF} 
\multirow{-2}{*}{\cellcolor[HTML]{FFFFFF}{ anaphor\_agreement}} &
  { anaphor\_number\_agreement} &
  \cellcolor[HTML]{A9C085}{\color[HTML]{254495} Systematicity} &
  { Logical Operations;Distribution} &
  {\color[HTML]{383A3C} 1;2} \\ \midrule
\rowcolor[HTML]{FFFFFF} 
\cellcolor[HTML]{FFFFFF}{ } &
  { determiner\_noun\_agreement\_1} &
  \cellcolor[HTML]{A9C085}{\color[HTML]{254495} Systematicity} &
  { Logical Operations;Distribution} &
  {\color[HTML]{383A3C} 1;2} \\
\rowcolor[HTML]{FFFFFF} 
\cellcolor[HTML]{FFFFFF}{ } &
  { determiner\_noun\_agreement\_2} &
  \cellcolor[HTML]{A9C085}{\color[HTML]{254495} Systematicity} &
  { Distribution;Logical Operations} &
  {\color[HTML]{383A3C} 1;2} \\
\rowcolor[HTML]{FFFFFF} 
\cellcolor[HTML]{FFFFFF}{ } &
  { determiner\_noun\_agreement\_irregular\_1} &
  \cellcolor[HTML]{A4B9DB}{\color[HTML]{4B3C74} Logical Operations} &
  { Systematicity;Distribution} &
  {\color[HTML]{4C535E} 0;1} \\
\rowcolor[HTML]{FFFFFF} 
\cellcolor[HTML]{FFFFFF}{ } &
  { determiner\_noun\_agreement\_irregular\_2} &
  \cellcolor[HTML]{C8BBCF}{\color[HTML]{423671} Distribution} &
  { Logical Operations;Systematicity} &
  {\color[HTML]{363F32} 1;1} \\
\rowcolor[HTML]{FFFFFF} 
\cellcolor[HTML]{FFFFFF}{ } &
  { determiner\_noun\_agreement\_with\_adj\_2} &
  \cellcolor[HTML]{A9C085}{\color[HTML]{254495} Systematicity} &
  { Logical Operations;Distribution} &
  {\color[HTML]{383A3C} 1;2} \\
\rowcolor[HTML]{FFFFFF} 
\cellcolor[HTML]{FFFFFF}{ } &
  { determiner\_noun\_agreement\_with\_adj\_irregular\_1} &
  \cellcolor[HTML]{C8BBCF}{\color[HTML]{423671} Distribution} &
  { Logical Operations;Systematicity} &
  {\color[HTML]{383A3C} 1;2} \\
\rowcolor[HTML]{FFFFFF} 
\cellcolor[HTML]{FFFFFF}{ } &
  { determiner\_noun\_agreement\_with\_adj\_irregular\_2} &
  \cellcolor[HTML]{A4B9DB}{\color[HTML]{4B3C74} Logical Operations} &
  { Systematicity;Distribution} &
  {\color[HTML]{4C535E} 0;1} \\
\rowcolor[HTML]{FFFFFF} 
\multirow{-8}{*}{\cellcolor[HTML]{FFFFFF}{ determiner\_noun\_agreement}} &
  { determiner\_noun\_agreement\_with\_adjective\_1} &
  \cellcolor[HTML]{A9C085}{\color[HTML]{254495} Systematicity} &
  { Logical Operations;Distribution} &
  {\color[HTML]{383A3C} 1;2} \\ \midrule
\rowcolor[HTML]{FFFFFF} 
\cellcolor[HTML]{FFFFFF}{ } &
  { irregular\_past\_participle\_adjectives} &
  \cellcolor[HTML]{A9C085}{\color[HTML]{254495} Systematicity} &
  { Logical Operations;Attribute Variation} &
  {\color[HTML]{383A3C} 1;2} \\
\rowcolor[HTML]{FFFFFF} 
\multirow{-2}{*}{\cellcolor[HTML]{FFFFFF}{ irregular\_forms}} &
  { irregular\_past\_participle\_verbs} &
  \cellcolor[HTML]{C8BBCF}{\color[HTML]{423671} Distribution} &
  { Logical Operations;Systematicity} &
  {\color[HTML]{363F32} 1;1} \\ \midrule
\rowcolor[HTML]{FFFFFF} 
\cellcolor[HTML]{FFFFFF}{ } &
  { distractor\_agreement\_relational\_noun} &
  \cellcolor[HTML]{C8BBCF}{\color[HTML]{423671} Distribution} &
  { Logical Operations;Systematicity;Attribute Variation} &
  {\color[HTML]{1D2715} 1;1;2} \\
\rowcolor[HTML]{FFFFFF} 
\cellcolor[HTML]{FFFFFF}{ } &
  { distractor\_agreement\_relative\_clause} &
  \cellcolor[HTML]{A9C085}{\color[HTML]{254495} Systematicity} &
  { Logical Operations;Distribution} &
  {\color[HTML]{383A3C} 1;2} \\
\rowcolor[HTML]{FFFFFF} 
\cellcolor[HTML]{FFFFFF}{ } &
  { irregular\_plural\_subject\_verb\_agreement\_1} &
  \cellcolor[HTML]{C8BBCF}{\color[HTML]{423671} Distribution} &
  { Systematicity;Logical Operations;Attribute Variation} &
  {\color[HTML]{383A3C} 0;1;2} \\
\rowcolor[HTML]{FFFFFF} 
\cellcolor[HTML]{FFFFFF}{ } &
  { irregular\_plural\_subject\_verb\_agreement\_2} &
  \cellcolor[HTML]{A9C085}Systematicity &
  { Logical Operations;Attribute Variation} &
  {\color[HTML]{383A3C} 1;2} \\
\rowcolor[HTML]{FFFFFF} 
\cellcolor[HTML]{FFFFFF}{ } &
  { regular\_plural\_subject\_verb\_agreement\_1} &
  \cellcolor[HTML]{A9C085}Systematicity &
  { Distribution;Logical Operations} &
  {\color[HTML]{383A3C} 1;2} \\
\rowcolor[HTML]{FFFFFF} 
\multirow{-6}{*}{\cellcolor[HTML]{FFFFFF}{ subject\_verb\_agreement}} &
  { regular\_plural\_subject\_verb\_agreement\_2} &
  \cellcolor[HTML]{A4B9DB}{\color[HTML]{4B3C74} Logical Operations} &
  { Systematicity;Attribute Variation} &
  {\color[HTML]{383A3C} 1;2} \\ \midrule
\multicolumn{5}{c}{\textbf{Semantics (n=9)}} \\ \midrule
\rowcolor[HTML]{FFFFFF} 
\cellcolor[HTML]{FFFFFF}{ } &
  { matrix\_question\_npi\_licensor\_present} &
  \cellcolor[HTML]{C8BBCF}{\color[HTML]{423671} Distribution} &
  { Logical Operations;Systematicity} &
  {\color[HTML]{363F32} 1;1} \\
\rowcolor[HTML]{FFFFFF} 
\cellcolor[HTML]{FFFFFF}{ } &
  { npi\_present\_1} &
  \cellcolor[HTML]{C8BBCF}{\color[HTML]{423671} Distribution} &
  { Logical Operations;Systematicity} &
  {\color[HTML]{383A3C} 1;2} \\
\rowcolor[HTML]{FFFFFF} 
\cellcolor[HTML]{FFFFFF}{ } &
  { npi\_present\_2} &
  \cellcolor[HTML]{C8BBCF}{\color[HTML]{423671} Distribution} &
  { Logical Operations;Systematicity} &
  {\color[HTML]{383A3C} 1;2} \\
\rowcolor[HTML]{FFFFFF} 
\cellcolor[HTML]{FFFFFF}{ } &
  { only\_npi\_licensor\_present} &
  \cellcolor[HTML]{C8BBCF}{\color[HTML]{423671} Distribution} &
  { Logical Operations;Systematicity} &
  {\color[HTML]{383A3C} 1;2} \\
\rowcolor[HTML]{FFFFFF} 
\multirow{-5}{*}{\cellcolor[HTML]{FFFFFF}{ npi\_licensing}} &
  { sentential\_negation\_npi\_licensor\_present} &
  \cellcolor[HTML]{C8BBCF}{\color[HTML]{423671} Distribution} &
  { Logical Operations;Systematicity} &
  {\color[HTML]{383A3C} 1;2} \\ \midrule
\rowcolor[HTML]{FFFFFF} 
\cellcolor[HTML]{FFFFFF}{ } &
  { existential\_there\_quantifiers\_1} &
  \cellcolor[HTML]{C8BBCF}{\color[HTML]{423671} Distribution} &
  { Logical Operations;Systematicity} &
  {\color[HTML]{4C535E} 0;1} \\
\rowcolor[HTML]{FFFFFF} 
\cellcolor[HTML]{FFFFFF}{ } &
  { existential\_there\_quantifiers\_2} &
  \cellcolor[HTML]{C8BBCF}{\color[HTML]{423671} Distribution} &
  { Systematicity;Logical Operations} &
  {\color[HTML]{383A3C} 1;2} \\
\rowcolor[HTML]{FFFFFF} 
\cellcolor[HTML]{FFFFFF}{ } &
  { superlative\_quantifiers\_1} &
  \cellcolor[HTML]{C8BBCF}{\color[HTML]{423671} Distribution} &
  { Logical Operations;Systematicity} &
  {\color[HTML]{383A3C} 1;2} \\
\rowcolor[HTML]{FFFFFF} 
\multirow{-4}{*}{\cellcolor[HTML]{FFFFFF}{ quantifiers}} &
  { superlative\_quantifiers\_2} &
  \cellcolor[HTML]{A4B9DB}{\color[HTML]{4B3C74} Logical Operations} &
  { Distribution;Systematicity} &
  {\color[HTML]{363F32} 1;1} \\ \midrule
\multicolumn{5}{c}{\textbf{Syntax (n=26)}} \\ \midrule
\rowcolor[HTML]{FFFFFF} 
\cellcolor[HTML]{FFFFFF}{ } &
  { causative} &
  \cellcolor[HTML]{F3DEA0}{\color[HTML]{3E4186} Attribute Variation} &
  { Logical Operations;Systematicity} &
  {\color[HTML]{363F32} 1;1} \\
\rowcolor[HTML]{FFFFFF} 
\cellcolor[HTML]{FFFFFF}{ } &
  { drop\_argument} &
  \cellcolor[HTML]{C8BBCF}{\color[HTML]{423671} Distribution} &
  { Logical Operations;Systematicity} &
  {\color[HTML]{383A3C} 1;2} \\
\rowcolor[HTML]{FFFFFF} 
\cellcolor[HTML]{FFFFFF}{ } &
  { inchoative} &
  \cellcolor[HTML]{F3DEA0}{\color[HTML]{3E4186} Attribute Variation} &
  { Logical Operations;Progression} &
  {\color[HTML]{383A3C} 1;2} \\
\rowcolor[HTML]{FFFFFF} 
\cellcolor[HTML]{FFFFFF}{ } &
  { intransitive} &
  \cellcolor[HTML]{C8BBCF}{\color[HTML]{423671} Distribution} &
  { Logical Operations;Systematicity} &
  {\color[HTML]{383A3C} 1;2} \\
\rowcolor[HTML]{FFFFFF} 
\cellcolor[HTML]{FFFFFF}{ } &
  { passive\_1} &
  \cellcolor[HTML]{F3DEA0}{\color[HTML]{3E4186} Attribute Variation} &
  { Logical Operations;Systematicity;Distribution} &
  {\color[HTML]{1D2715} 1;1;2} \\
\rowcolor[HTML]{FFFFFF} 
\cellcolor[HTML]{FFFFFF}{ } &
  { passive\_2} &
  \cellcolor[HTML]{F3DEA0}{\color[HTML]{3E4186} Attribute Variation} &
  { Logical Operations;Systematicity;Distribution} &
  {\color[HTML]{1D2715} 1;1;2} \\
\rowcolor[HTML]{FFFFFF} 
\multirow{-7}{*}{\cellcolor[HTML]{FFFFFF}{ argument\_structure}} &
  { transitive} &
  \cellcolor[HTML]{A4B9DB}{\color[HTML]{4B3C74} Logical Operations} &
  { Systematicity;Distribution} &
  {\color[HTML]{4C535E} 0;1} \\ \midrule
\rowcolor[HTML]{FFFFFF} 
\cellcolor[HTML]{FFFFFF}{ } &
  { ellipsis\_n\_bar\_1} &
  \cellcolor[HTML]{C8BBCF}{\color[HTML]{423671} Distribution} &
  { Systematicity;Logical Operations} &
  {\color[HTML]{383A3C} 1;2} \\
\rowcolor[HTML]{FFFFFF} 
\multirow{-2}{*}{\cellcolor[HTML]{FFFFFF}{ ellipsis}} &
  { ellipsis\_n\_bar\_2} &
  \cellcolor[HTML]{C8BBCF}{\color[HTML]{423671} Distribution} &
  { Logical Operations;Systematicity} &
  {\color[HTML]{383A3C} 1;2} \\ \midrule
\rowcolor[HTML]{FFFFFF} 
\cellcolor[HTML]{FFFFFF}{ } &
  { wh\_questions\_object\_gap} &
  \cellcolor[HTML]{C8BBCF}{\color[HTML]{423671} Distribution} &
  { Logical Operations;Systematicity} &
  {\color[HTML]{363F32} 1;1} \\
\rowcolor[HTML]{FFFFFF} 
\cellcolor[HTML]{FFFFFF}{ } &
  { wh\_questions\_subject\_gap} &
  \cellcolor[HTML]{C8BBCF}{\color[HTML]{423671} Distribution} &
  { Logical Operations;Attribute Variation} &
  {\color[HTML]{383A3C} 1;2} \\
\rowcolor[HTML]{FFFFFF} 
\cellcolor[HTML]{FFFFFF}{ } &
  { wh\_questions\_subject\_gap\_long\_distance} &
  \cellcolor[HTML]{C8BBCF}{\color[HTML]{423671} Distribution} &
  { Logical Operations;Systematicity} &
  {\color[HTML]{383A3C} 1;2} \\
\rowcolor[HTML]{FFFFFF} 
\cellcolor[HTML]{FFFFFF}{ } &
  { wh\_vs\_that\_no\_gap} &
  \cellcolor[HTML]{C8BBCF}{\color[HTML]{423671} Distribution} &
  { Attribute Variation} &
  {\color[HTML]{444D5F} 1} \\
\rowcolor[HTML]{FFFFFF} 
\cellcolor[HTML]{FFFFFF}{ } &
  { wh\_vs\_that\_no\_gap\_long\_distance} &
  \cellcolor[HTML]{C8BBCF}{\color[HTML]{423671} Distribution} &
  { Logical Operations;Systematicity} &
  {\color[HTML]{383A3C} 1;2} \\
\rowcolor[HTML]{FFFFFF} 
\cellcolor[HTML]{FFFFFF}{ } &
  { wh\_vs\_that\_with\_gap} &
  \cellcolor[HTML]{C8BBCF}{\color[HTML]{423671} Distribution} &
  { Logical Operations;Systematicity} &
  {\color[HTML]{363F32} 1;1} \\
\rowcolor[HTML]{FFFFFF} 
\multirow{-7}{*}{\cellcolor[HTML]{FFFFFF}{ filler\_gap\_dependency}} &
  { wh\_vs\_that\_with\_gap\_long\_distance} &
  \cellcolor[HTML]{C8BBCF}{\color[HTML]{423671} Distribution} &
  { Systematicity;Logical Operations} &
  {\color[HTML]{4C535E} 0;1} \\ \midrule
\rowcolor[HTML]{FFFFFF} 
\cellcolor[HTML]{FFFFFF}{ } &
  { adjunct\_island} &
  \cellcolor[HTML]{C8BBCF}{\color[HTML]{423671} Distribution} &
  { Logical Operations} &
  {\color[HTML]{444D5F} 1} \\
\rowcolor[HTML]{FFFFFF} 
\cellcolor[HTML]{FFFFFF}{ } &
  { complex\_NP\_island} &
  \cellcolor[HTML]{A4B9DB}{\color[HTML]{4B3C74} Logical Operations} &
  { Distribution;Systematicity} &
  {\color[HTML]{363F32} 1;1} \\
\rowcolor[HTML]{FFFFFF} 
\cellcolor[HTML]{FFFFFF}{ } &
  { coordinate\_structure\_constraint\_complex\_left\_branch} &
  \cellcolor[HTML]{A4B9DB}{\color[HTML]{4B3C74} Logical Operations} &
  { Distribution;Attribute Variation;Systematicity} &
  {\color[HTML]{2D2D2D} 1;2;2} \\
\rowcolor[HTML]{FFFFFF} 
\cellcolor[HTML]{FFFFFF}{ } &
  { coordinate\_structure\_constraint\_object\_extraction} &
  \cellcolor[HTML]{A4B9DB}{\color[HTML]{4B3C74} Logical Operations} &
  { Distribution;Systematicity} &
  {\color[HTML]{363F32} 1;1} \\
\rowcolor[HTML]{FFFFFF} 
\cellcolor[HTML]{FFFFFF}{ } &
  { left\_branch\_island\_echo\_question} &
  \cellcolor[HTML]{C8BBCF}{\color[HTML]{423671} Distribution} &
  { Logical Operations;Systematicity} &
  {\color[HTML]{363F32} 1;1} \\
\rowcolor[HTML]{FFFFFF} 
\cellcolor[HTML]{FFFFFF}{ } &
  { left\_branch\_island\_simple\_question} &
  \cellcolor[HTML]{C8BBCF}{\color[HTML]{423671} Distribution} &
  { Systematicity;Logical Operations} &
  {\color[HTML]{383A3C} 1;2} \\
\rowcolor[HTML]{FFFFFF} 
\cellcolor[HTML]{FFFFFF}{ } &
  { sentential\_subject\_island} &
  \cellcolor[HTML]{C8BBCF}{\color[HTML]{423671} Distribution} &
  { Logical Operations;Systematicity} &
  {\color[HTML]{383A3C} 1;2} \\
\rowcolor[HTML]{FFFFFF} 
\multirow{-8}{*}{\cellcolor[HTML]{FFFFFF}{ island\_effects}} &
  { wh\_island} &
  \cellcolor[HTML]{C8BBCF}{\color[HTML]{423671} Distribution} &
  { Logical Operations;Systematicity} &
  {\color[HTML]{383A3C} 1;2} \\ \midrule
\rowcolor[HTML]{FFFFFF} 
\cellcolor[HTML]{FFFFFF}{ } &
  { animate\_subject\_passive} &
  \cellcolor[HTML]{F3DEA0}{\color[HTML]{3E4186} Attribute Variation} &
  { Logical Operations;Systematicity} &
  {\color[HTML]{363F32} 1;1} \\
\rowcolor[HTML]{FFFFFF} 
\multirow{-2}{*}{\cellcolor[HTML]{FFFFFF}{ s-selection}} &
  { animate\_subject\_trans} &
  \cellcolor[HTML]{A9C085}Systematicity &
  { Logical Operations;Distribution} &
  {\color[HTML]{383A3C} 1;2} \\ \midrule
\multicolumn{5}{c}{\textbf{Syntax-Semantics (n=14)}} \\ \midrule
\rowcolor[HTML]{FFFFFF} 
\cellcolor[HTML]{FFFFFF}{ } &
  { principle\_A\_c\_command} &
  \cellcolor[HTML]{A4B9DB}{\color[HTML]{4B3C74} Logical Operations} &
  { Distribution;Systematicity} &
  {\color[HTML]{383A3C} 1;2} \\
\rowcolor[HTML]{FFFFFF} 
\cellcolor[HTML]{FFFFFF}{ } &
  { principle\_A\_case\_1} &
  \cellcolor[HTML]{A4B9DB}{\color[HTML]{4B3C74} Logical Operations} &
  { Distribution;Systematicity} &
  {\color[HTML]{383A3C} 1;2} \\
\rowcolor[HTML]{FFFFFF} 
\cellcolor[HTML]{FFFFFF}{ } &
  { principle\_A\_case\_2} &
  \cellcolor[HTML]{C8BBCF}{\color[HTML]{423671} Distribution} &
  { Logical Operations;Systematicity} &
  {\color[HTML]{383A3C} 1;2} \\
\rowcolor[HTML]{FFFFFF} 
\cellcolor[HTML]{FFFFFF}{ } &
  { principle\_A\_domain\_1} &
  \cellcolor[HTML]{A4B9DB}{\color[HTML]{4B3C74} Logical Operations} &
  { Systematicity;Distribution} &
  {\color[HTML]{4C535E} 0;1} \\
\rowcolor[HTML]{FFFFFF} 
\cellcolor[HTML]{FFFFFF}{ } &
  { principle\_A\_domain\_2} &
  \cellcolor[HTML]{C8BBCF}{\color[HTML]{423671} Distribution} &
  { Logical Operations;Systematicity} &
  {\color[HTML]{363F32} 1;1} \\
\rowcolor[HTML]{FFFFFF} 
\cellcolor[HTML]{FFFFFF}{ } &
  { principle\_A\_domain\_3} &
  \cellcolor[HTML]{A4B9DB}{\color[HTML]{4B3C74} Logical Operations} &
  { Distribution;Systematicity} &
  {\color[HTML]{383A3C} 1;2} \\
\rowcolor[HTML]{FFFFFF} 
\multirow{-7}{*}{\cellcolor[HTML]{FFFFFF}{ binding}} &
  { principle\_A\_reconstruction} &
  \cellcolor[HTML]{C8BBCF}{\color[HTML]{423671} Distribution} &
  { Logical Operations;Systematicity} &
  {\color[HTML]{383A3C} 1;2} \\ \midrule
\rowcolor[HTML]{FFFFFF} 
\cellcolor[HTML]{FFFFFF}{ } &
  { existential\_there\_object\_raising} &
  \cellcolor[HTML]{C8BBCF}{\color[HTML]{423671} Distribution} &
  { Logical Operations;Systematicity} &
  {\color[HTML]{383A3C} 1;2} \\
\rowcolor[HTML]{FFFFFF} 
\cellcolor[HTML]{FFFFFF}{ } &
  { existential\_there\_subject\_raising} &
  \cellcolor[HTML]{C8BBCF}{\color[HTML]{423671} Distribution} &
  { Attribute Variation;Logical Operations} &
  {\color[HTML]{383A3C} 1;2} \\
\rowcolor[HTML]{FFFFFF} 
\cellcolor[HTML]{FFFFFF}{ } &
  { expletive\_it\_object\_raising} &
  \cellcolor[HTML]{C8BBCF}{\color[HTML]{423671} Distribution} &
  { Logical Operations;Attribute Variation} &
  {\color[HTML]{383A3C} 1;2} \\
\rowcolor[HTML]{FFFFFF} 
\cellcolor[HTML]{FFFFFF}{ } &
  { tough\_vs\_raising\_1} &
  \cellcolor[HTML]{F3DEA0}{\color[HTML]{3E4186} Attribute Variation} &
  { Logical Operations;Systematicity;Distribution} &
  {\color[HTML]{1D2715} 1;1;2} \\
\rowcolor[HTML]{FFFFFF} 
\multirow{-5}{*}{\cellcolor[HTML]{FFFFFF}{ control\_raising}} &
  { tough\_vs\_raising\_2} &
  \cellcolor[HTML]{F3DEA0}{\color[HTML]{3E4186} Attribute Variation} &
  { Logical Operations;Systematicity} &
  {\color[HTML]{363F32} 1;1} \\ \midrule
\rowcolor[HTML]{FFFFFF} 
\cellcolor[HTML]{FFFFFF}{ } &
  { only\_npi\_scope} &
  \cellcolor[HTML]{C8BBCF}{\color[HTML]{423671} Distribution} &
  { Systematicity;Logical Operations} &
  {\color[HTML]{383A3C} 1;2} \\
\rowcolor[HTML]{FFFFFF} 
\multirow{-2}{*}{\cellcolor[HTML]{FFFFFF}{ npi\_licensing}} &
  { sentential\_negation\_npi\_scope} &
  \cellcolor[HTML]{C8BBCF}{\color[HTML]{423671} Distribution} &
  { Logical Operations;Systematicity} &
  {\color[HTML]{383A3C} 1;2} \\ \bottomrule
\end{tabular}
\caption{RPM category mapping for all 67 BLiMP phenomena. Each row lists the linguistic field (morphology/syntax/semantics), the phenomenon (UID), the primary RPM category, and secondary categories with their $\Delta$ scores. The primary category is the highest-scoring assignment from our pattern mapping; $\Delta$ for a secondary category shows the score difference to the primary (smaller $\Delta$ means closer tie). Secondary categories are shown as ``Category;$\Delta$'' and indicate alternative organisational principles that are nearly compatible with the phenomenon under our scheme.}
\label{tab:uid_rpm_mapping}
\end{figure*}

\pagebreak
\pagebreak
\onecolumn
\end{document}